\documentclass[10pt,letterpaper]{article}
\usepackage[margin=1in]{geometry}
\usepackage{times}
\usepackage{amsmath,amssymb,amsthm}
\usepackage{booktabs,graphicx,array}
\usepackage{multirow}
\usepackage{microtype}
\usepackage{needspace}
\usepackage{placeins}
\usepackage{float}
\usepackage{flafter}
\usepackage{url}
\usepackage{natbib}
\usepackage[hidelinks]{hyperref}
\usepackage{fancyhdr}
\renewcommand{\topfraction}{0.92}
\renewcommand{\bottomfraction}{0.5}
\renewcommand{\textfraction}{0.08}
\setcitestyle{authoryear,round,citesep={;},aysep={,},yysep={;}}
\hypersetup{pdfauthor={Shenshen Gao, Junrui Wei, Zhao Zhang, Ju Zhang},pdftitle={SQCAD: Lifecycle-Aware Authorization for Scope-Qualified Persistent Memory in Long-Term Agents}}
\newtheorem{theorem}{Theorem}

\newcommand{\SQCAD}{\textsc{SQCAD}}
\newcommand{\keep}{\mathsf{keep}}
\newcommand{\archive}{\mathsf{archive}}
\newcommand{\probe}{\mathsf{probe}}
\newcommand{\defer}{\mathsf{defer}}
\newcommand{\E}{\mathbb{E}}
\title{\SQCAD{}: Lifecycle-Aware Authorization for\\Scope-Qualified Persistent Memory in Long-Term Agents}
\author{%
\begin{tabular}{@{}c@{\hspace{1.8em}}c@{}}
Shenshen Gao & Junrui Wei \\
\small Shanghai University of Finance and Economics &
\small Huawei Technologies Co., Ltd. \\
\small \texttt{gss2021111610@163.com} &
\small \texttt{201706061908@zjut.edu.cn} \\
\\[-2pt]
Zhao Zhang & Ju Zhang\thanks{Corresponding author.} \\
\small College of Intelligence and Computing &
\small Technical College for the Deaf \\
\small Tianjin University & \small Tianjin University of Technology \\
\small Tianjin 300350, China & \small Tianjin 300384, China \\
\small \texttt{williezz@163.com} & \small \texttt{juzhang@email.tjut.edu.cn}
\end{tabular}%
}
\date{}
\begin{document}
\maketitle

\begin{abstract}
Agent-memory systems typically rank records by their usefulness to the current query, but persistent authorization asks a different question: whether a record may keep influencing decisions that have not arrived. Relevance is calibrated on recorded use, whereas authorization is a claim about decisions that history has not yet settled; refining the first does not by itself answer the second. To address this problem we formalize persistent authorization as a sequential decision problem, first proving that any binary rule reading a score incurs unavoidable worst-case regret when it conflates states whose optimal keep/archive decisions differ, and deriving an exact fixed-continuation decomposition separating representation loss from execution error. Guided by both results, we propose \SQCAD{}, a lifecycle controller whose qualification, authorization, competitive access, and bounded recovery share one scope- and lineage-qualified evidence state. Separating persistent permission from temporary access lets an archived record answer a query without being reauthorized. LifecycleBench makes these decisions measurable by scoring both branches of every keep/archive action under a common continuation. On LifecycleBench, scope and correction lower execution error from 8.05 to 7.50 without moving the information floor, while lineage lowers that floor from 1.72 to 0.063 where it applies and elsewhere leaves it unchanged. Experiments on the public tasks place the structured-prior guard first: it attains the highest frozen LoCoMo F1 of the evaluated methods under a common contract at 97.6\% less authorized decision memory than the ActMem adapter's full-store authorization. The 97.6\% reduction refers to authorized tokens under the two budget policies, not to a by-product of retrieval quality. The LongMemEval-S comparisons are descriptive and mostly against matched-contract adapters; we do not read them as end-to-end superiority. The criterion binds any system that commits a persistent decision on a scalar score, whether the decision governs retention, eviction, or admission. Qualification and lineage move different regret terms, so accuracy alone cannot tell them apart. Fixed-view authorization-removal ablations change full-run F1 by at most 0.039 in point estimate; at a matched item budget the full-data controls differ by about 0.019 F1 and do not consistently favor either arm.

\end{abstract}

\section{Introduction}
Agent memory carries facts, constraints, and intermediate conclusions across interactions. Retrieval evaluates whether a record helps the current query; persistent authorization determines whether it remains eligible to influence later decisions. A once-useful instruction may become invalid after a scope change, a frequently retrieved record may have been superseded, and an infrequently used record may be the only recoverable bridge to a future task. Each case depends on the consequences of retaining access, including which observations retention will make available.

Existing memory systems differ substantially in what they retain, from hierarchical paging and reflective streams \citep{packer2023memgpt,letta,park2023generative} to associative graphs \citep{amem,rasmussen2025zep} and typed or verified stores \citep{wang2025mirix,zhong2026hingemem}, and in how they revise it, whether by write-time compression \citep{simplemem}, outcome-conditioned worth \citep{memoryworth}, or temporal causal revision \citep{trivium}; surveys and evaluation suites map this space further \citep{zhang2025agentsurvey,du2025memorysurvey}. Despite these differences in representation and revision, the persistent commitment remains tethered to a single scalar interface: where such a system commits a keep/archive decision, it reads a relevance score over the current query. Consider two histories containing the same query-matching instruction: in one a compatible replacement has already appeared, in the other the update has not yet arrived. A relevance score assigns the same value to both although the correct persistent actions differ, and no amount of calibration restores a distinction the interface cannot carry. The obstruction is informational, and it sits at the decision rather than at the retrieval that precedes it.

\paragraph{Research gap.}
Which information must therefore be retained to determine a memory's long-horizon authorization, and how should a controller act when that information is insufficient? We study the keep/archive decision itself rather than the retrieval built on top of it, because that decision changes not only what a later query retrieves but what a later decision observes. Current instruments do not reach that decision: on a natural trajectory the kept and archived branches are never compared under one continuation, so a representation can look adequate on downstream QA while discarding the distinctions that decide future authorization. Measuring this needs three things not presently available together: a lower bound for score-only commitment, a decomposition into representation and execution loss, and a paired setting that observes both branches under one continuation.

We supply all three. Guided by the first two, we build the controller and release the instrument on which each term is measurable: the bound fixes which distinctions the qualification state has to carry, and the decomposition decides whether a remaining loss calls for a richer state or a better rule. \SQCAD{} (\emph{Scope-Qualified Competitive Access Decay}) is that controller. It represents each record with a qualified evidence state: lineage, scope/version, validity, and censoring/recovery. LifecycleBench supplies the instrument, pairing keep/archive futures under one continuation so that both loss terms become separately computable.

\paragraph{Contributions.}
\begin{itemize}
\item \textbf{A qualification state, and what it must record} (Section~\ref{sec:method}, evaluated here on the binary keep/archive decision). The bound fixes which distinctions cannot be dropped; \SQCAD{} carries them as explicit state and separates persistent permission from temporary exposure, so an archived record can answer one query without being reauthorized. One of those fields, retained rather than discarded, moves the measured floor by an order of magnitude on the failure mode it targets, and leaves the floor unchanged outside that mode (Section~\ref{sec:offline}).
\item \textbf{A lower bound for score-only commitment} (Theorem~\ref{thm:fiber}). When a score conflates two states whose optimal persistent actions have opposite signs, every randomized score-only rule incurs worst-case regret bounded away from zero, so the obstruction belongs to the information rather than to the policy.
\item \textbf{An exact decomposition of commitment regret} (Theorem~\ref{thm:decomposition}). Under a fixed continuation, regret splits into an irreducible information term $\mathcal I(Z)$ and a nonnegative execution term $\mathcal E(h;Z)$, separating an inadequate representation from a rule that uses its input badly.
\item \textbf{A paired-intervention instrument} (Section~\ref{sec:experiments}). LifecycleBench, a released benchmark of 225 counterfactual worlds scoring both branches of every keep/archive action under a common continuation, with a provenance ledger separating native values from matched-contract adapters (Appendix~\ref{app:baselines}).
\end{itemize}

\section{Persistent authorization as a decision problem}
\label{sec:theory}
The question this section formalises is a single one: at time $t$, should this record stay eligible to influence what comes later? Three things bear on the answer: what the agent believes, the physical state of the store, and what the agent will be able to observe afterwards, which depends on both.

Let $X_t=(B_t,S_t)$ be the post-observation state at time $t\le H$, pairing a belief $B_t$ with a physical memory state $S_t$ whose form Section~\ref{sec:method} specifies. An action $a\in\{\keep,\archive,\probe,\defer\}$ changes both, through a joint kernel $K_t^a(dx',do\mid x)$; the marginal $T_t^a$ is taken after the resulting observation, so the Bayesian update is already applied. For bounded utility $\ell_t$, terminal payoff $g_{H+1}$, and $\gamma\in(0,1]$, define
\begin{equation}
\begin{aligned}
Q_t(x,a)&=\ell_t(x,a)+\gamma\int V_{t+1}(x')T_t^a(dx'\mid x),\\
V_t(x)&=\max_a Q_t(x,a),\qquad
\Delta_t(x)=Q_t(x,\keep)-Q_t(x,\archive).
\end{aligned}
\label{eq:contrast}
\end{equation}
Storage, exposure, and probing costs enter the utility. The sign of $\Delta_t$ then identifies the preferred commitment: keep when it is positive, archive when it is negative. The benchmark evaluates this contrast under a fixed continuation policy $\pi$, written $\tau_s^\pi=V_s^\pi(\keep)-V_s^\pi(\archive)$; it does not solve optimal control in general.

The continuation term carries two kinds of consequence. After an action, the physical state becomes $S'$ and the belief becomes $B^{a,S'}$; the agent may then observe something further and update to $B^{a,S',O}$. Writing $A_t^a$ for the value the access change alone is expected to yield, and $I_t^a$ for what the additional observation adds, set
\begin{equation}
A_t^a=\E[V_{t+1}(B^{a,S'},S')\mid x,a],\qquad
I_t^a=\E[V_{t+1}(B^{a,S',O},S')\mid x,a]-A_t^a.
\end{equation}
Then $Q_t=\ell_t+\gamma A_t^a+\gamma I_t^a$: the first term is what the action costs now, and the remaining two are what it changes about the future. The identity is bookkeeping rather than a causal claim from observational traces, and it specifies which consequences a proposed summary must preserve.

Two questions follow. When must a score fail, and when it does, how much of the loss belongs to the score rather than to the rule that reads it?

\subsection{A score collision can force commitment error}
The first question is whether any scalar can serve at all. A \emph{fiber} of a score is the set of states the score maps to one value, and the answer is no whenever a fiber holds states that disagree about the commitment. The bound is not a statement that scalarization fails as such: a sufficient scalar such as $E[\Delta\mid Z]$ has no opposite-sign fiber and the bound is vacuous for it. The obstruction is a score that loses the sign-relevant distinction, not the scalar format. That sufficient scalar is evaluator-side: it is defined from the branch contrast the controller is trying to decide, so it cannot be an input at decision time. The design question is therefore which observable distinctions approximate it, not whether a scalar can represent it in principle. We do not claim that the five fields are necessary; they are one observable refinement, and the experiments test which distinctions move which term.
\begin{theorem}[Score-fiber lower bound]
\label{thm:fiber}
Fix the utility, horizon, and continuation. Suppose a score $R_t$ maps two states to the same value, while $\Delta_t(x_+)\ge m_+>0$ and $\Delta_t(x_-)\le-m_-<0$. Every possibly randomized binary commitment rule observing only $R_t(x)$ has worst-case regret at least
\begin{equation}
\frac{m_+m_-}{m_++m_-}.
\label{eq:floor}
\end{equation}
\end{theorem}
If the score induces keep probability $p$, the regret is at least $(1-p)m_+$ on the first state and at least $pm_-$ on the second, so the best a rule can do is balance them, which gives the bound. The premise is essential: a score that already preserves the commitment contrast need not fail. This is a worst-case statement: it says a score must fail somewhere, not how the resulting loss divides. The next subsection gives its fixed-continuation counterpart, and the two coincide under the balancing weights $\pi_+=m_-/(m_++m_-)$.

\subsection{Representation loss and controller error under a fixed continuation}
Fix a continuation policy $\pi$ and a distribution over worlds with integrable branch values, and let $W$ be a world drawn from it. Let
$\Delta(W)=V^\pi(W,\keep)-V^\pi(W,\archive)$. A controller observes only
$Z=q(W)$ and chooses a binary action $h(Z)$. Define $\mu(z)=\E[\Delta(W)\mid Z=z]$,
$A(z)=\E[\Delta(W)_+\mid Z=z]$, and $B(z)=\E[(-\Delta(W))_+\mid Z=z]$.
The representation-level Bayes action is $h_Z^*(z)=\keep$ when $\mu(z)\ge0$ and
$\archive$ otherwise. Regret $R(h)$ is the expected difference between the better paired branch and the branch selected by $h$. Controller randomization is independent of $W$ conditional on $Z$.
\begin{theorem}[Fixed-continuation regret decomposition]
\label{thm:decomposition}
For any possibly randomized binary controller restricted to $Z$,
\begin{equation}
R(h)=\E[\min\{A(Z),B(Z)\}]+
\E\left[|\mu(Z)|\Pr\{h(Z)\ne h_Z^*(Z)\mid Z\}\right].
\label{eq:decomposition}
\end{equation}
The first term, $\mathcal I(Z)$, is the minimum regret among controllers restricted to $Z$. The second term, $\mathcal E(h;Z)$, is the excess regret from their decisions. Equivalently, $\mathcal I(Z)=\tfrac12(\E|\Delta|-\E|\mu(Z)|)$.
\end{theorem}
\paragraph{Proof.}
Condition on $Z=z$: keeping incurs expected regret $B(z)$ and archiving $A(z)$, so a controller that keeps with probability $p(z)$ pays $p(z)B(z)+(1-p(z))A(z)$. Subtracting $\min\{A(z),B(z)\}$ gives the second term in Eq.~\eqref{eq:decomposition}, because $|\mu(z)|=|A(z)-B(z)|$.

If $Z'$ refines $Z$, conditional Jensen's inequality gives $\mathcal I(Z')\le\mathcal I(Z)$: more information can reduce the best attainable loss, while an actual controller can still incur greater execution error. Both terms are standard binary Bayes decision analysis, related to value-preserving state abstraction \citep{li2006abstraction,abel2020abstraction}: $\mathcal I$ is a conditional-mean loss and $\mathcal E$ the usual excess over the Bayes action. What the decomposition defines is an estimand, a quantity to be estimated from data rather than asserted, and neither term is recoverable from retrieval quality: a discarded branch is unobserved on a natural trajectory, and both become computable only once paired branches exist. Appendix~\ref{app:decomposition} gives the proof and held-out diagnostic; Appendix~\ref{app:closure} retains uniform closure as a stronger condition.
\begin{figure*}[!t]
\centering
\includegraphics[width=0.98\textwidth]{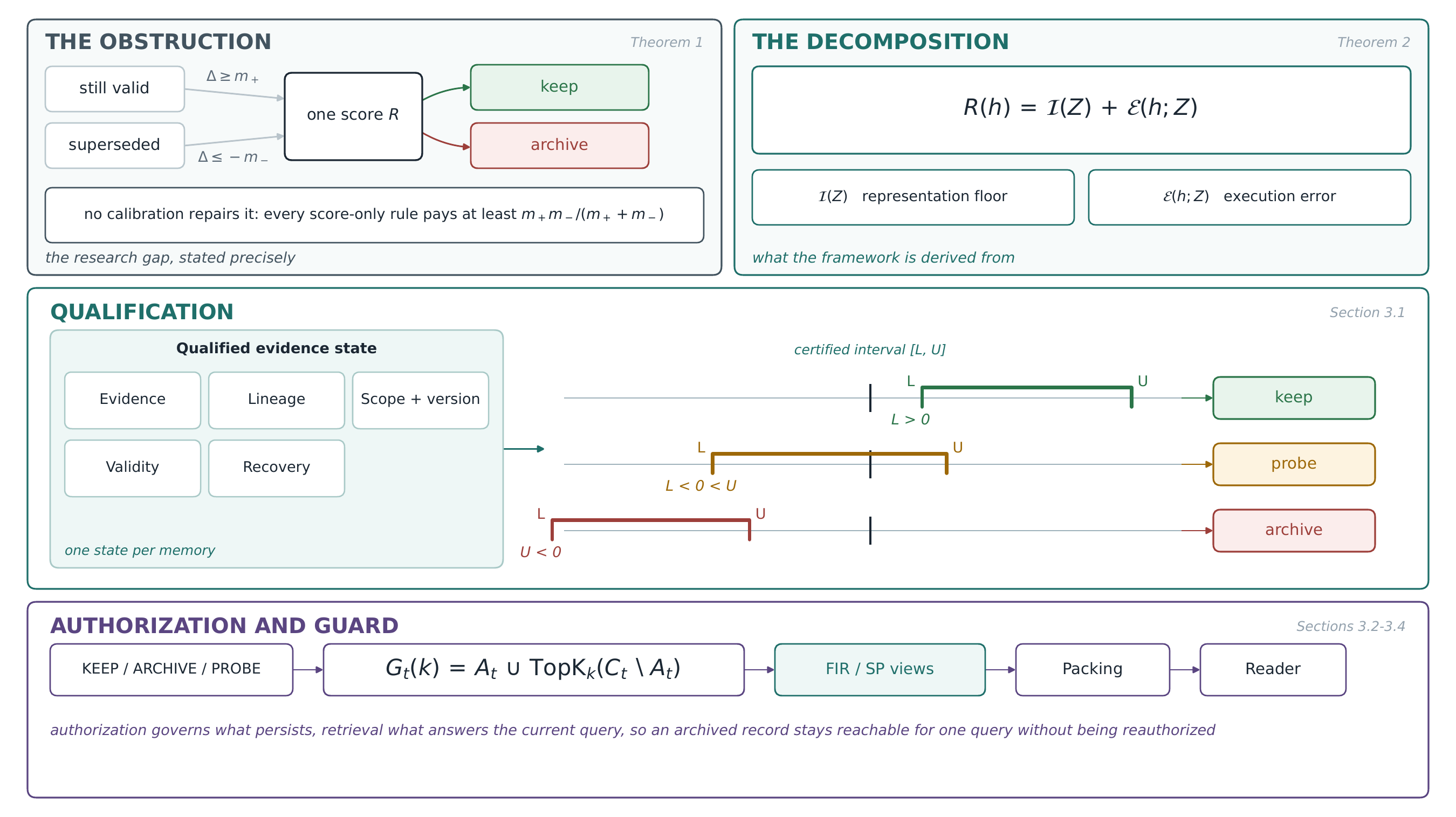}
\caption{The two results and the controller they derive. A single score returns the same value for two records whose contrasts have opposite signs, and no calibration repairs it: every score-only rule pays at least $m_+m_-/(m_++m_-)$ (Theorem~\ref{thm:fiber}), which is the research gap stated precisely. The design comes from the decomposition, in which commitment regret separates into an irreducible representation floor $\mathcal{I}(Z)$ and a nonnegative execution error $\mathcal{E}(h;Z)$ (Theorem~\ref{thm:decomposition}). A qualified evidence state supplies the floor, folded into a certified interval $[L,U]$ whose position relative to zero names the commitment.}
\label{fig:framework}
\end{figure*}

\section{\SQCAD{}: qualification, authorization, and access}
\label{sec:method}
Section~\ref{sec:theory} fixes what a persistent commitment must distinguish; this section fixes how the controller decides. \SQCAD{} carries one qualified evidence state per memory and commits one action from it. Figure~\ref{fig:framework} shows the pipeline end to end: qualification turns public evidence into a certified interval on the commitment contrast, authorization commits a persistent action from where that interval sits relative to zero, and a bounded guard allocates scarce query-time access without changing persistent permission. An interactive walkthrough in the supplementary release traces all four steps on four constructed decisions, so the pipeline can be inspected rather than only read.

\subsection{Qualification: a certified interval}
For each memory and decision scope, the state records evidence and its contradictions, lineage links, scope/version, validity, and periods of unavailability. The controller turns that state into an interval $[L,U]$ on the commitment contrast $\Delta_t$ (keep minus archive, Eq.~\eqref{eq:contrast}), and where the interval sits relative to zero names a qualification: \emph{positive} if $L>0$, \emph{negative} if $U<0$, \emph{unresolved} if it straddles zero, and \emph{mismatch} if the record falls outside the decision scope. The comparison is strict: an interval touching zero stays unresolved, because reading a boundary case as certified would silently widen the error rate the certificate declares. The interface builds the interval from successful probes: with $\bar\Delta_n$ the mean of $n$ observed contrasts and $\sigma$ their sub-Gaussian scale, $[\bar\Delta_n-b_n,\bar\Delta_n+b_n]$ with $b_n=\sigma\sqrt{2\log(\pi^2n^2/(3\alpha))/n}$ contains the true contrast with probability at least $1-\alpha$ simultaneously for every $n$. Two limits bound it: the radius covers estimation error, not the approximation error of a compressed state (Appendix~\ref{app:closure} gives a sufficient condition no controller here estimates), and the guarantee is conditional on a declared margin, so a near-zero contrast stays unresolved by design rather than resolved at unbounded cost. Controllers below read the qualification directly, taking its sign from rules rather than materializing an interval.

\subsection{Authorization: committing from the interval}
Commitment is then a rule on the qualification rather than a threshold on a score. The qualification rule archives negative and mismatched evidence and keeps the rest. The lineage rule also archives unresolved conflicts, so a superseded record whose replacement has not arrived does not stay authorized. The probe-willing rule keeps only what is positive and lets the guard recover the rest. A negative qualification forbids later probing, so archiving is not always reversible in one step.

\subsection{Competitive access and the guard}
Authorization sets persistent permission; access is a separate and scarcer resource, since one record's active slot is another's lost capacity. Records enter chronologically; when the retained set exceeds the item budget the controller archives the weakest eligible record under support, protection, and version rules, breaking ties stably, and ranking and packing then hold the reader within its token budget. For the authorized set $A_t$, candidate pool $C_t$, and guard budget $k$, the reader may access $G_t(k)=A_t\cup\operatorname{TopK}_k(C_t\setminus A_t)$. That exposure is temporary and leaves persistent permission untouched; it is meaningful only because archived records stay recoverable. The cost the design reduces is therefore authorized memory and reader exposure, not physical storage. Deletion would need a different objective and experiment.

\subsection{Two instantiations of one view}
The LLM controllers read a \emph{view} instead of the interval: the public fields the controller is shown before it commits. FIR and SP are not independent methods but two such views, the second built on the first. FIR is a finite-impulse-response smoother over the observable order: a lexical score is replaced by the $0.25/0.50/0.25$ weighted average of it and its two chronological neighbours, endpoints padded by repetition and ties broken stably on memory ID, and the high-pass residual is charged a penalty of $0.08$ so that an isolated lexical spike reads as noise rather than as evidence. SP, the structured response prior, keeps that smoothing and adds a candidate-proposal rule on top of it. From each high-scoring seed whose text is an interrogative anchor sharing at least two content tokens with the query, it takes the next turn in the same session and ranks the resulting candidates by $s(m)=\delta(m)+0.10\,r(m)$, where $r(m)$ is the candidate's clipped lexical score and $\delta(m)=+0.35$ unless the candidate is itself a question, in which case $\delta(m)=-0.35$. On conversational tasks the smoothed scores are packed under item and reader-token budgets; on LifecycleBench the LLM commits from decision-time sessions through setting-specific instantiations of the same two views: FIR is the same temporal filter, while SP scores from the support of visible user--assistant edges instead of the proposal rule above (Appendix~\ref{app:protocol}), with the decision memory kept visible in every variant. Both use guard budget 16 (Appendix~\ref{app:protocol}). Because the view precedes commitment, changing it can change authorization itself.

\section{Experiments}
\label{sec:experiments}
\subsection{Contracts, baselines, and complete coverage}
We use LoCoMo \citep{maharana2024locomo} (1,986 questions over 10 conversations), LongMemEval-S \citep{wu2024longmemeval} (500 questions), and LifecycleBench (225 seeded worlds, 25 per mechanism family), which gives every controller the same action space and regret reference by providing paired keep/archive futures under a common continuation. The binary instantiation evaluates persistent authorization on the authorization-shaped benchmark; on the retrieval-shaped pair the interface arbitrates access under a fixed reader budget, where its cost result is measured. \SQCAD{}'s interface also permits probe and defer, and budgeted probes occur in the fixed continuation, but model-selected probe/defer branches are outside this contract. Only the evaluator reads hidden futures; the controller sees public inputs only, and no gold label is exposed to the model.

We evaluate five backbones: Qwen3-8B, DeepSeek-Flash, GLM-5.3-Flash, Claude Sonnet 5, and GPT-5.6-terra, against ActMem, Memory Worth, Trivium, Oblivion (the last run as its official decay core), and two \SQCAD{} guard configurations. The four displayed comparators implement published mechanisms under a shared input, action, and reader contract. Appendix~\ref{app:baselines} records each as an adapter rather than a native-system reproduction and takes no part in any ranking; Oblivion runs from its official published code, and other systems enter the score-surface audit (Appendix~\ref{app:surfaces}).

On public tasks, contexts, chronological masking, and accounting are frozen before generation, so answer F1 varies with the backbone while hit, evidence recall, reader tokens, and storage do not: Tables~\ref{tab:locomo} and \ref{tab:longmemeval} report the F1 block per backbone and those quantities once as shared columns. LoCoMo uses its official token-F1 code; LongMemEval-S uses token F1 under our reader contract, not its native judge accuracy. The LifecycleBench columns and the cost contract behind their utility scale are defined in Appendix~\ref{app:protocol}; because that scale is set by a successful future task rather than normalized to $[0,1]$, a regret gap of $0.8$ spans more than the whole neutral band and is a decision difference rather than a rounding artifact. Main-table comparisons are descriptive (Appendix~\ref{app:inference}).

\subsection{Cross-backbone quality and lifecycle control}
\label{sec:crossbackbone}
On LoCoMo (Table~\ref{tab:locomo}), \SQCAD{} (SP guard) attains the highest frozen F1 on every backbone, 0.2766--0.3182, at hit/recall 0.6773/0.6210, while authorizing roughly a fortieth of ActMem's 13{,}343.8 tokens at the higher F1. At the fixed 12-item budget the two guards authorize 323.9 and 330.3 tokens, and the untransformed control 329.9, so the 97.6\% saving is relative to ActMem's full-store adapter rather than a quantity produced by the keep/archive decision; we report it as a budget and accounting property. The untransformed control falls below ActMem on every backbone (Table~\ref{tab:guard_control}, Appendix~\ref{app:controls}), which locates the gain in the recorded view and budget combination rather than in the authorization machinery alone. The decay-only baseline is the instructive cost case: its official decay core authorizes 822.8 tokens, 2.5$\times$ either guard, to reach 0.0440--0.0749, below ActMem on every backbone and above both the Memory Worth and Trivium adapters. These LoCoMo orderings are descriptive; the resolved block is LongMemEval-S.
\begin{table}[!ht]
\caption{LoCoMo: answer F1 per backbone, with the exposure and cost columns fixed before generation, identical across backbones. Bold marks the better of the two \SQCAD{} guards within each backbone and the best \SQCAD{} operating point per shared cost axis; neither denotes an overall win. Oblivion is the official decay core under the shared contract (Appendix~\ref{app:baselines}).}
\label{tab:locomo}
\centering\footnotesize
\setlength{\tabcolsep}{1.8pt}
\begin{tabular}{@{}lrrrrrrrrr@{}}
\toprule
& \multicolumn{5}{c}{Answer F1 $\uparrow$} & \multicolumn{4}{c}{Shared exposure and cost} \\
\cmidrule(lr){2-6}\cmidrule(lr){7-10}
Method & Qwen & DeepSeek & GLM & Claude & Terra & Hit $\uparrow$ & Recall $\uparrow$ & Ctx. $\downarrow$ & Auth. $\downarrow$ \\
\midrule
ActMem~\citep{actmem} & 0.2484 & 0.2826 & 0.2468 & 0.2675 & 0.2822 & 0.5825 & 0.5265 & 290.6 & 13,343.8 \\
Memory Worth~\citep{memoryworth} & 0.0404 & 0.0451 & 0.0346 & 0.0256 & 0.0276 & 0.0111 & 0.0090 & 246.1 & 246.1 \\
Trivium~\citep{trivium} & 0.0362 & 0.0432 & 0.0299 & 0.0227 & 0.0258 & 0.0174 & 0.0143 & 196.8 & 196.8 \\
Oblivion~\citep{oblivion} & 0.0638 & 0.0749 & 0.0440 & 0.0516 & 0.0624 & 0.0717 & 0.0525 & 389.7 & 822.8 \\
\SQCAD{} (FIR guard) & 0.2626 & 0.2995 & 0.2643 & 0.2774 & 0.2842 & 0.6358 & 0.5831 & \textbf{213.8} & 330.3 \\
\SQCAD{} (SP guard) & \textbf{0.2768} & \textbf{0.3182} & \textbf{0.2766} & \textbf{0.2941} & \textbf{0.2981} & \textbf{0.6773} & \textbf{0.6210} & 214.7 & \textbf{323.9} \\
\midrule
\multicolumn{10}{@{}l}{\emph{Physical stored bytes are not reduced by archiving: 13{,}343.8 on LoCoMo.}} \\
\bottomrule
\end{tabular}
\end{table}

LongMemEval-S is where the frozen comparisons resolve (Table~\ref{tab:longmemeval}): 34 of 40 tests are significant under Holm correction applied within dataset, of which 32 favour \SQCAD{} and 2 favour ActMem, under the conditional assumptions in Appendix~\ref{app:inference}. Of the 32 \SQCAD{}-favoring comparisons, 30 are against the Memory Worth, Trivium and Oblivion adapters; the two against ActMem are both on Terra. The guards authorize roughly a 46th of the 74,092.1 tokens ActMem authorizes, about 2\% of physical storage. On each backbone the better of the two guards is no more than 0.038 below the strongest adapter where the pair trails; the FIR guard alone trails by 0.0430 on Qwen, and on Terra the guards are ahead by 0.1155. This is not an equivalence claim: the difference is paid in reader context, not correctness. ActMem leads on Qwen and Claude, FIR on GLM and Terra, SP on DeepSeek; the guards are never strictly ordered. The decay-only baseline costs 5,894.2 tokens, 3.7$\times$ the guards, to land at 0.0430--0.1346, and its recall of 0.0439 against a hit rate of 0.3854 is the sharper tell. A fixed-view authorization-removal ablation (Appendix~\ref{app:auth_removal}) changes full-run F1 by at most 0.039 in point estimate; because literal removal also enlarges the eligible set, the matched-budget controls are the relevant test. On the full data those controls differ by about 0.019 F1: on LongMemEval-S they are ties, while on LoCoMo both random and relevance selection are slightly better than lifecycle selection, so we do not claim a selection benefit. The ablation is QA-neutral in six of eight 20-trace comparisons. We therefore attribute the F1 differences here to the view and packing rather than to the keep/archive decision, and we do not claim an accuracy gain from authorization.
\begin{table}[!ht]
\caption{LongMemEval-S: answer F1 per backbone, with the exposure and cost columns fixed before generation, identical across backbones. Bold marks the better of the two \SQCAD{} guards within each backbone and the best \SQCAD{} operating point per shared cost axis; neither denotes an overall win.}
\label{tab:longmemeval}
\centering\footnotesize
\setlength{\tabcolsep}{1.8pt}
\begin{tabular}{@{}lrrrrrrrrr@{}}
\toprule
& \multicolumn{5}{c}{Answer F1 $\uparrow$} & \multicolumn{4}{c}{Shared exposure and cost} \\
\cmidrule(lr){2-6}\cmidrule(lr){7-10}
Method & Qwen & DeepSeek & GLM & Claude & Terra & Hit $\uparrow$ & Recall $\uparrow$ & Ctx. $\downarrow$ & Auth. $\downarrow$ \\
\midrule
ActMem~\citep{actmem} & 0.4184 & 0.4505 & 0.2951 & 0.4690 & 0.3139 & 0.9729 & 0.3461 & 746.2 & 74,092.1 \\
Memory Worth~\citep{memoryworth} & 0.1127 & 0.0705 & 0.0787 & 0.0672 & 0.0793 & 0.0708 & 0.0350 & 1,942.5 & 1,942.5 \\
Trivium~\citep{trivium} & 0.1029 & 0.0592 & 0.0708 & 0.0600 & 0.0779 & 0.0479 & 0.0276 & 1,753.4 & 1,753.4 \\
Oblivion~\citep{oblivion} & 0.1346 & 0.1075 & 0.0430 & 0.0606 & 0.1058 & 0.3854 & 0.0439 & 3,439.5 & 5,894.2 \\
\SQCAD{} (FIR guard) & 0.3754 & 0.4343 & \textbf{0.2968} & 0.4542 & \textbf{0.4294} & 0.9750 & 0.3315 & \textbf{1,644.8} & \textbf{1,602.0} \\
\SQCAD{} (SP guard) & \textbf{0.3805} & \textbf{0.4557} & 0.2702 & \textbf{0.4580} & 0.4245 & \textbf{0.9771} & \textbf{0.3422} & 1,713.6 & 1,604.5 \\
\midrule
\multicolumn{10}{@{}l}{\emph{Physical stored bytes are not reduced by archiving: 74{,}092.1 on LongMemEval-S.}} \\
\bottomrule
\end{tabular}
\end{table}

The LLM LifecycleBench rows are not used as evidence: the released controllers collapse to one action per mechanism family (at most nine effective decisions), so the deterministic policy comparison below is the primary lifecycle evidence. Qualitatively, \SQCAD{} (FIR guard) attains the lowest frozen regret on four of five backbones, while the decay-only baseline authorizes 7.4--8.3 tokens per world and never leads its block, the weakest adapter on three of five. The informative case is a reversal inside one method: \SQCAD{} (SP guard) leads LoCoMo on Qwen yet reaches a value of $-2.28$ (regret 4.31) here, below both the untransformed control and the named adapters, with no change to the controller. A view that improves the reader can damage the decision. That is the separation the decomposition formalizes, visible within one method rather than only across systems. The two sides differ in size: SP's LoCoMo advantage over FIR is 0.014 F1 points, while here the same change moves the guard from its block's best value to its worst, a 2.59-unit swing. These 40 comparisons are descriptive.

Table~\ref{tab:decomposition} reports the main-text LifecycleBench test: it separates information from execution on the 225 paired worlds. The complete deterministic policy table, including keep-all, archive-all and the oracle reference, is Table~\ref{tab:det} in Appendix~\ref{app:controls}. The family-shift result is 1.9851 for all three summaries, and the R3 holdout changes no family outside version\_update; we do not read these in-family numbers as a generalization estimate.

\subsection{Deterministic controls and mechanism tests}
\label{sec:deterministic}
Table~\ref{tab:family} (Appendix~\ref{app:controls}) resolves deterministic policy differences by mechanism family, and the appendix retains the remaining policies and continuation switches alongside it. The three \SQCAD{} policies, qualification, qualification with lineage, and probe-willing, change the initial commitment rule under the same follow-on environment.

The family breakdown is sharp and interpretable. Lineage eliminates version-update regret entirely, from 74.4 to 0; because the families are equally sized, version update contributes 89.8\% of the qualification policy's total regret (macro mean 9.22, median 0, mean excluding version update 1.06; Appendix~\ref{app:weights} varies that weighting), so lineage removes a single well-identified failure mode rather than producing a diffuse improvement. Probe-willing reduces hitchhiker and neutral regret at the cost of a small harmful-stale loss. The generator exposes an explicit same-scope version conflict and the lineage rule detects exactly that condition.

The continuation ablation fixes the initial lineage-aware action and changes only the subsequent rollout, so no-lineage retains the initial lineage-informed choice. Censoring dominates this layer: disabling it raises regret from 0.94 to 11.0, a twelvefold increase, while no-lineage, no-probe, no-qualification, and no-restore leave the aggregate unchanged (Table~\ref{tab:switches}). The load-bearing follow-on component in these worlds is therefore the one that tracks which records were unavailable when a decision was made, not the ones that re-rank access.

\paragraph{Why the deterministic rules lead.}
The rules resolve worlds the family label cannot. Collapsing any controller to one action per mechanism family leaves the LLM rows unchanged, at 2.56 to 2.66 regret, but raises probe-willing from 0.0634 to 1.7196. Those are exactly the two values the information floors of Table~\ref{tab:decomposition} take, and the agreement is an identity rather than a coincidence: probe-willing is measurable with respect to the lineage summary and reaches its floor with execution error of zero, so the released rule is Bayes-optimal for the released representation, and flattening it discards precisely what that representation adds.

We also audit seven scalar surfaces, six proxies inspired by observable mechanisms in named methods plus an internal local-effect control, on the same worlds. Six contain opposite-sign fibers at eight-decimal score precision, where the Trivium-inspired proxy has none, which is what makes the audit informative rather than automatic; several proxies share the same version-update witness, so the row count is not itself independent evidence (Appendix~\ref{app:surfaces}).

\subsection{Offline validation of representation and execution}
\label{sec:offline}
We replay the released public-only rules on the same paired worlds under three nested summaries: query-target token overlap; that overlap with scope compatibility and visible correction; and those fields plus a live lexical lineage counterpart. All exclude world IDs, family labels, and hidden outcomes. Table~\ref{tab:decomposition} verifies Theorem~\ref{thm:decomposition} for rules restricted to each summary. Scope qualification lowers the rule's execution error from 8.05 to 7.50 without moving the information floor at 1.72, a pure execution improvement. Adding lineage lowers the floor to 0.0634 and leaves 0.258 execution regret: an information improvement. Five-fold held-out lookup attains the same floors on unseen worlds, but refitting with a whole mechanism family held out removes the ordering: all three summaries reach 1.9851 (Table~\ref{tab:lofo}). The floors are in-family quantities.
\begin{table}[!ht]
\caption{Offline decomposition on 225 paired worlds. Each released public rule observes only its listed summary. Information is the empirical minimum regret for that summary, execution is excess rule regret, and bold marks the lowest loss. These are lexical public replay controls, distinct from the simulator policies and LLM adapters.}
\label{tab:decomposition}
\centering\small
\setlength{\tabcolsep}{3pt}
\begin{tabular}{@{}lrrrr@{}}
\toprule
Public summary / rule & Cells & Information & Execution & Regret \\
\midrule
Overlap / relevance & 5 & 1.7196 & 8.0546 & 9.7743 \\
+ scope, correction / qualify & 6 & 1.7196 & 7.4966 & 9.2162 \\
+ lineage / qualify-lineage & 8 & \textbf{0.0634} & \textbf{0.2579} & \textbf{0.3213} \\
\bottomrule
\end{tabular}
\end{table}

\section{Discussion}
\label{sec:discussion}
No amount of calibration or threshold tuning repairs an opposite-sign collision, because the distinction was never in the input; the audit finds such fibers on six of its seven surfaces, and the survivor depends on future demand rather than present relevance. The bound constrains the interface without prescribing the representation: it says which distinctions a scalar cannot carry, not which additional fields restore them. It also explains why the scalar interface persists, since a score is the cheapest summary a store can offer a model and refining its calibration keeps raising the reported number while the commitment floor stays where it was. Where the bound stops, the decomposition takes over as a design instrument. Qualification and lineage both change behaviour but move different quantities, and the offline replay separates them: scope qualification improves how the rule uses distinctions it already has and leaves the information floor at 1.72, while lineage lowers that floor to 0.0634 on the version-update family it targets. Better rules over the existing fields are the cheaper repair, and the ceiling they cannot pass is set by the representation; retaining the invalidation evidence that relevance discards is what raises that ceiling. Execution error moving while the floor holds is therefore a gain the representation did not have to earn.

{\raggedright LoCoMo and LongMemEval-S are retrieval-shaped, with a one-query horizon, while LifecycleBench is authorization-shaped. Reporting all three is what makes the ordering changes above readable, because the two properties come apart in both directions: the configuration that reads best need not decide best, and the reversal appears inside a single method rather than only across systems. \SQCAD{}'s SP guard leads LoCoMo on Qwen and, with no change to the controller, reaches the worst value in its LifecycleBench block (Section~\ref{sec:crossbackbone}), a 2.59-unit swing set against a 0.014 F1 advantage on the other side. Retrieval quality and lifecycle control are therefore separate properties of the same representation, which is what the decomposition formalizes and what the three datasets together let a reader check.\par}

Three practices follow. Separate the reading view from the decision state: one representation is consumed by two processes, and optimizing for the reader can degrade the controller. Report answer quality, reader context, and authorized storage together, because a recoverable archive trades between them. Retain invalidation and exception evidence even when it contributes little to retrieval, since that is what the information floor is made of. These three practices are the transferable part of the result; they can be adopted one at a time, and \SQCAD{} is one way to operationalize them. The supplementary release carries an authored walkthrough of four such decisions, where a reader can step through the qualification state and watch the two continuations diverge. It is aimed at a reader meeting the mechanism for the first time: four constructed scenarios show what each field of the certificate buys, and where a relevance score would have committed the same way to opposite-sign states. What would extend the result is trajectories whose branches are paired without being constructed, which is also its clearest limit; the model comparisons rest on single frozen runs, so we read small margins as descriptive rather than decisive.

\Needspace{6\baselineskip}
\section{Conclusion}
Persistent authorization asks whether a memory may keep influencing decisions that have not arrived, which is a sequential decision and not the one agent memory is usually evaluated on. The obstruction is structural rather than a calibration failure, and it belongs to the interface rather than to memory stores: any system whose persistent binary decision rests on a scalar summary inherits the bound as soon as that scalar collides opposite-sign states, and can separate its representation loss from its controller error once both branches are observed. Agent memory is the setting we instantiate, because there the two branches are the same record kept or archived, but the same structure governs retention, eviction, and admission wherever one score decides. The contribution is a criterion rather than a system: the bound says when no scalar can serve, the decomposition says whether a richer representation or a better rule is the repair available, and the paired instrument makes that claim checkable. Two repairs that move different regret terms need not raise downstream accuracy alike, so accuracy alone cannot tell them apart, and the terms that separate them are independent of this simulator, these backbones, and the guard budget. What changes is what the signal must preserve: not how well it predicts present usefulness, but which future authorization distinctions it keeps available. Persistent authorization is a property of the memory decision, not a by-product of retrieval quality.

\section*{AI use statement}
Generative AI tools were used for research ideation and execution: in that role they assisted the study's planning, the design of its experimental methodology, and its theoretical development, including the formulation of the paper's mathematical claims and the development of their proofs, together with the implementation of the controller, the LifecycleBench generator, the baseline adapters, and the analysis and table-generation code. As recommended disclosure, they assisted retrieval and discovery, literature search and the identification of related work, the drafting of sections of the paper, editing for readability, and the preparation of figures. Assistance also covered code and experiment-script review, table reconstruction, offline analysis of frozen outputs, and critical review. We have not used generative AI tools to generate synthetic datasets: LifecycleBench is produced by deterministic program code under fixed seeds, and no model generated any dataset content. We have not used generative AI tools for translation. The remaining tasks carrying a required disclosure are not applicable to this work. The authors reviewed all AI-assisted work and take responsibility for the final content of this work, including its text, claims, and artifacts. Numerical evidence remains tied to recorded artifacts: each table is generated from a frozen run whose SHA-256 hash the provenance ledger records, and the authors verified the code, the proofs, the results, the references, and the submission materials against those artifacts.

\section*{Ethics statement}
This work uses public benchmark data and program-generated counterfactual worlds, with no new human-subject data collection. Authorization here is an experimental access-control abstraction. Keeping a physical archive is not a privacy-erasure mechanism, and the experiments do not establish safety under adversarial inputs or in deployed agents. Public and hidden benchmark layers must remain separated during controller evaluation.

\section*{Reproducibility statement}
Appendices~\ref{app:proofs}--\ref{app:protocol} specify assumptions, coverage, transformations, scoring, and provenance. Tables come from frozen artifacts with SHA-256 checks: 105 method--model--dataset cells over 121 hashed source artifacts, 75 lifecycle-compatible, including the separately run Oblivion baseline under the same contracts. Source, tests, table-provenance records, the LifecycleBench release, and an interactive case study are provided as supplementary material (Appendix~\ref{app:protocol} inventories the release); LifecycleBench keeps its public and hidden layers separate and source hashes accompany the artifact.

\bibliographystyle{plainnat}
\bibliography{references_sqcad}
\appendix
\renewcommand{\topfraction}{0.92}
\renewcommand{\bottomfraction}{0.6}
\renewcommand{\textfraction}{0.06}
\renewcommand{\floatpagefraction}{0.75}
\section{Assumptions and proofs}
\label{app:proofs}
All state, observation, and qualification spaces are standard Borel, and the kernels and rewards are measurable. The action set is finite. The horizon is finite, the discount is in $(0,1]$, and terminal values and rewards are bounded. Belief updates are well defined on the relevant support. A score-only rule cannot inspect the within-fiber state. For the certificate, the closure inequalities must hold for all stages and all actions used to compute the continuation, with radii fixed before the certification decision.

\subsection{Score-fiber bound}
At the common score, let $p$ denote the rule's keep probability. In $x_+$ its expected binary commitment regret is at least $(1-p)m_+$; in $x_-$ it is at least $pm_-$. Hence
\begin{equation}
\inf_{p\in[0,1]}\max\{(1-p)m_+,pm_-\}=\frac{m_+m_-}{m_++m_-}.
\end{equation}
The balancing probability is $p=m_+/(m_++m_-)$. The bound is attained when the two contrasts equal their stated margins; it is therefore sharp for this two-state experiment. It constrains binary commitments. Allowing a third action that abstains changes the decision problem and requires pricing that action explicitly. The same argument applies to fixed-policy branch contrasts when the continuation and utility are held fixed.

\paragraph{Necessity is about the contrast partition, not the field list.}
Theorem~\ref{thm:fiber} applies to the fibers of any representation $Z$, not only to a scalar score. If $Z$ maps $x_+$ and $x_-$ to the same value while their contrasts have opposite signs, every $Z$-measurable binary rule pays at least $m_+m_-/(m_++m_-)$; hence any representation with zero worst-case regret must separate states with opposite-signed contrasts. This is a necessity statement for the contrast partition. Applied to the committing decision, the same bound says that on an unidentified pair the best committing rule has worst-case error at least $1/2$ and worst-case regret at least $m_+m_-/(m_++m_-)$; only probing or abstaining can beat that bound; whether either lowers regret in a given world depends on the information the action yields and its cost. This is a necessity statement for the gate, not for the five fields. It does not establish that the five fields in Section~\ref{sec:method} are necessary, nor that they are minimal: $E[\Delta\mid Z]$ is a sufficient scalar but is evaluator-side, because it is defined from the branch values the controller has not yet observed. The experiments test which observable distinctions move which regret term; they are sufficiency and witness evidence on the released benchmark, not a minimality theorem.

\subsection{Decomposition, refinement, and offline protocol}
\label{app:decomposition}
Theorem~\ref{thm:decomposition} requires integrable branch values, a fixed world distribution, and a controller whose action probability depends only on $Z$. Conditional on $Z=z$, write $p(z)=\Pr(h=\keep\mid Z=z)$ with independent controller randomness. Regret is $p(z)B(z)+(1-p(z))A(z)$, minimized by keep when $A(z)\ge B(z)$. Since $A+B=\E[|\Delta|\mid Z]$ and $A-B=\mu$, its minimum is $(\E[|\Delta|\mid Z]-|\mu|)/2$. Averaging proves both expressions for $\mathcal I(Z)$ and the nonnegative execution term. At $\mu=0$, either action has the same expected regret.

If $Z=f(Z')$, the tower property gives $\E[\mu(Z')\mid Z]=\mu(Z)$. Conditional Jensen's inequality implies $\E|\mu(Z')|\ge\E|\mu(Z)|$, so $\mathcal I(Z')\le\mathcal I(Z)$. The information term is zero exactly when positive and negative contrasts do not coexist with positive conditional mass in a cell, up to null sets. None of these statements implies that a learned controller improves when its input changes.

The offline audit is a post hoc diagnostic using the uniform empirical distribution on the 225 released worlds. It constructs the following nested summaries from the public layer before joining evaluator values: (i) the number of lowercase alphanumeric query tokens shared with the target; (ii) that number plus target scope compatibility and a visible update/correction sharing at least two target tokens; (iii) those fields plus a live, introduced, same-scope counterpart sharing at least three target tokens and not resolved by a visible event. Thresholds and rules are taken from the released example controller. No world ID, family, variant, oracle label, or future value is a representation feature. Token overlap is used only as a public lexical control.

We replay relevance (keep at overlap at least two), qualify (keep when scope-compatible and not visibly corrected), and qualify-lineage (additionally require no live counterpart). The evaluator checks that each rule's action is constant within each representation cell before applying the theorem. Table~\ref{tab:decomposition} reports all three controls; the identity residual is below $10^{-12}$. The public lexical lineage rule has regret 0.3213, whereas the simulator's recorded lineage rule has regret 0.9443. Their implementations differ, so these are separate controls, not replacement scores.

To separate in-sample information floors from rule fitting, we also estimate each cell's mean contrast using four folds and select a sign on the fifth. Five folds use SHA-256 ID ordering balanced within mechanism family. IDs and families determine the split only; each held-out decision uses its public summary and means learned on other worlds. Empty training cells would use the training-wide mean. Across all folds no held-out cell is unseen. Out-of-fold regrets are 1.7196, 1.7196, and 0.0634 for the three summaries, respectively. This is an evaluator-trained diagnostic on the existing generator, with all mechanism families represented in training; it is not an unseen-family evaluation or a model prompt supplied with test labels. It cannot establish population sufficiency from a finite-support information floor.

Frozen LLM actions are checked against their exact paired branch values separately. Their prompts contain more information than these coarse summaries, so their actions need not be measurable with respect to the summaries. We do not infer a coarse representation's execution term by subtracting its floor from an LLM's regret. Such a subtraction could be negative and would violate the theorem's premise.

The five-fold diagnostic above is balanced within mechanism family, so every held-out cell is seen in training and the out-of-fold regret reproduces the in-sample floor. Table~\ref{tab:lofo} asks the stronger question by refitting with one whole mechanism family held out: a world whose cell does not appear in the other eight receives the training-wide mean contrast, which keeps the assigned action constant within the family and the rule measurable with respect to the summary. In sample the lineage summary reduces regret from 9.7743 to 0.3213; under family shift all three summaries reach 1.9851 and the in-sample ordering disappears. This 1.9851 is the regret of a rule fitted without the held-out family, not an information floor; it should not be read as the 0.0634 floor worsening to 1.9851. The per-family detail locates the reason: the lineage cells that carry the version-update contrast are specific to that family, so a rule fitted on the other eight assigns its fallback action there and returns that family's undivided floor of 14.9065. The offline summaries are accordingly family-confounded: their cells do not carry a sign that is invariant across mechanism families, which bounds what the in-sample floors establish, and which is the diagnostic a natural-trajectory corpus would have to displace. We therefore treat the lineage result as a benchmark-specific diagnostic of version-conflict resolution, not as evidence that it transfers to independently designed mechanisms. On the R3 unseen-geometry holdout (20 episodes per cell, with held-out entity, task difficulty, and shifted rescue/flip slots), the lineage gate reduces qualification regret from 118.68 to 0 on version\_update/update\_before and leaves every other family unchanged; the benefit is specific to version conflicts, not a general mechanism.

A direct witness makes the relative necessity concrete. Two v3 worlds share the overlap+scope+resolved summary $(2,\text{true},\text{false})$: release \texttt{v3-7836a1472d872489} (\texttt{update\_after}) has $\tau=+43.4451$ (keep), while release \texttt{v3-8704275c55786ec3} (\texttt{update\_before}) has $\tau=-134.1700$ (archive). Their lineage flags differ, so the no-lineage summary maps both to the same cell and any rule reading it must commit the same action; the lineage gate separates them. The corresponding information floors are 1.7196 for overlap and scope and 0.0634 for lineage. This is a witness for the lineage distinction relative to the no-lineage summary, not a minimality claim for the five fields.

As an external knowledge-update check, we replay the 78 LongMemEval-S \texttt{knowledge-update} questions, each of which has an old and a new answer session. With the Qwen3-8B reader, answering from the new session alone gives token-F1 0.4639 and exact match 0.2821. Adding the old session before the new one lowers F1 to 0.2645 ($-0.1994$, question-bootstrap CI $[-0.2885,-0.1103]$); adding it after the new one gives 0.3593 ($-0.1046$, CI $[-0.1891,-0.0216]$). The old record therefore contaminates the current answer, and the order matters. The keep contexts are also longer, so this is not a pure content intervention; the before/after difference indicates that position, not only length, contributes. This is an external check of the version-conflict signature, but LongMemEval is still an attribute-controlled synthetic corpus, has no paired branch utility, and is not an independent mechanism family; we do not compute lifecycle regret from it.

\subsection{Uniform closure as a stronger sufficient condition}
\label{app:closure}
The following result is not used by the paired-world controllers. It states a sufficient condition for a compressed state to preserve action values. Let $Z_r=q_r(X_r)=(E_r,L_r,G_r,V_r,C_r)$ record evidence/uncertainty, lineage, scope/version, validity, and censoring/recovery. Assume quotient rewards $\bar\ell_r$, kernels $\bar T_r^a$, and terminal value $\bar g_{H+1}$ satisfy, for every relevant state and every action in the Bellman recursion,
\begin{align}
|\ell_r(x,a)-\bar\ell_r(q_r(x),a)|&\le\varepsilon_r, &
\|(q_{r+1})_\#T_r^a-\bar T_r^a\|_{\rm TV}&\le\eta_r,\label{eq:closure}\\
|g_{H+1}(x)-\bar g_{H+1}(q_{H+1}(x))|&\le\varepsilon_{H+1}.&&\nonumber
\end{align}
The total-variation convention is $\sup_A|P(A)-Q(A)|$. With $|\bar V_r|\le M_r$, define
\begin{equation}
b_{H+1}=\varepsilon_{H+1},\qquad
b_r=\varepsilon_r+\gamma(b_{r+1}+2M_{r+1}\eta_r).
\label{eq:radius}
\end{equation}
\begin{theorem}[Commitment error under uniform closure]
\label{thm:closure}
If Eq.~\eqref{eq:closure} holds from $t$ through $H$, then
$|Q_r(x,a)-\bar Q_r(q_r(x),a)|\le b_r$ and
$|\Delta_r(x)-\bar\Delta_r(q_r(x))|\le2b_r$.
Thus $\bar\Delta_r>2b_r$ certifies keep and $\bar\Delta_r<-2b_r$ certifies archive. Inside the band, neither binary sign is certified.
\end{theorem}
\paragraph{Proof and horizon dependence.}
Assume the value error at stage $r+1$ is at most $b_{r+1}$. Insert the full transition applied to $\bar V_{r+1}\circ q_{r+1}$ between the two Bellman integrals. One difference is bounded by $b_{r+1}$; the other is at most $2M_{r+1}\eta_r$ because $|\int f\,d(P-Q)|\le2\|f\|_\infty\|P-Q\|_{\rm TV}$. Adding reward error gives Eq.~\eqref{eq:radius}. Taking the maximum over the common action set preserves this bound; induction from the terminal condition and subtraction of the two action values complete the proof.
Unrolling the recurrence makes the temporal requirement explicit:
\begin{equation}
b_t=\sum_{r=t}^{H}\gamma^{r-t}\varepsilon_r+
2\sum_{r=t}^{H}\gamma^{r-t+1}M_{r+1}\eta_r+
\gamma^{H-t+1}\varepsilon_{H+1}.
\label{eq:unrolled}
\end{equation}
Errors in future observation dynamics can therefore affect a current authorization even when its immediate reward is represented exactly. If quotient rewards are bounded in magnitude by $L$, terminal values are zero, $\gamma=1$, and errors are uniformly $\varepsilon,\eta$, then for $n=H-t+1$ stages, $b_t\le n\varepsilon+L\eta n(n-1)$. The transition contribution grows quadratically in the worst case because a distorted successor distribution changes multiple future rewards.

\paragraph{From representation error to commitment risk.}
Choosing the larger quotient commitment value has binary regret at most $2b_t$: if its sign is wrong, the true contrast can have magnitude at most $2b_t$. Outside the certificate band the binary regret is zero. This separates a representation requirement from a decision rule: a compact state is adequate when its distortion is small relative to the action margin, not merely when it predicts average relevance well. Comparing commitment with probe/defer still requires their values; a valid binary sign alone does not choose among all four actions. The following induction gives the full proof.

\paragraph{Full induction.}
The terminal inequality gives $|V_{H+1}(x)-\bar V_{H+1}(q_{H+1}(x))|\le b_{H+1}$. Suppose the value bound holds at $r+1$. Write $P_x=(q_{r+1})_\#T_r^a(\cdot\mid x)$. For every action,
\begin{align}
|Q_r(x,a)-\bar Q_r(q_r(x),a)|
&\le\varepsilon_r+\gamma\left|\int V_{r+1}\,dT_r^a-\int\bar V_{r+1}\,d\bar T_r^a\right|\\
&\le\varepsilon_r+\gamma\left(b_{r+1}+\left|\int\bar V_{r+1}\,dP_x-\int\bar V_{r+1}\,d\bar T_r^a\right|\right)\\
&\le\varepsilon_r+\gamma(b_{r+1}+2M_{r+1}\eta_r)=b_r.
\end{align}
Taking maxima over the same finite action set preserves the bound for $V_r$ and $\bar V_r$, completing the induction. Applying the bound to keep and archive and using the triangle inequality yields $|\Delta_r-\bar\Delta_r|\le2b_r$. A quotient contrast larger than $2b_r$ is positive in the full state; a quotient contrast smaller than $-2b_r$ is negative. No binary sign follows within the band, and neither sign comparison establishes that commitment dominates probing. A finite-data estimate of $\varepsilon_r$ or $\eta_r$ would also need simultaneous coverage over the stated domain; an average empirical error does not supply the theorem's uniform bound.

\section{Deterministic controls and continuation ablations}
\label{app:controls}
\subsection{Guard configuration control}
Table~\ref{tab:guard_control} retains all results previously labeled SQCAD (base), now identified by the intervention: SQCAD without FIR/SP view transformations. This control retains the authorization and access machinery. Comparing it with the two main configurations assesses the recorded combinations of views and budgets, not an isolated view-removal effect or removal of the entire guard. An authorization-removal experiment with the view and budgets held fixed would be needed to isolate authorization's effect.
\begin{table}[!ht]
\caption{SQCAD without FIR/SP view transformations: the internal control omitted from the main comparisons. The authorization and access machinery remains in place; this is not a guard-removal experiment. All five backbones are retained, with the same metrics as the corresponding main table.}
\label{tab:guard_control}
\centering\small
\setlength{\tabcolsep}{3pt}
\begin{tabular}{@{}lrrrrr@{}}
\toprule
\multicolumn{6}{l}{\emph{LoCoMo}} \\
Model & F1 $\uparrow$ & Hit $\uparrow$ & Recall $\uparrow$ & Context $\downarrow$ & Auth. $\downarrow$ \\
\midrule
Qwen3-8B & 0.1276 & 0.2122 & 0.1899 & 348.2 & 329.9 \\
DeepSeek-Flash & 0.1391 & 0.2122 & 0.1899 & 348.2 & 329.9 \\
GLM-5.3-Flash & 0.1196 & 0.2122 & 0.1899 & 348.2 & 329.9 \\
Claude Sonnet 5 & 0.1173 & 0.2122 & 0.1899 & 348.2 & 329.9 \\
GPT-5.6-terra & 0.1289 & 0.2122 & 0.1899 & 348.2 & 329.9 \\
\midrule
\multicolumn{6}{l}{\emph{LongMemEval-S}} \\
Model & F1 $\uparrow$ & Hit $\uparrow$ & Recall $\uparrow$ & Context $\downarrow$ & Auth. $\downarrow$ \\
\midrule
Qwen3-8B & 0.2528 & 0.7542 & 0.1149 & 2,721.7 & 1,631.2 \\
DeepSeek-Flash & 0.2517 & 0.7542 & 0.1149 & 2,721.7 & 1,631.2 \\
GLM-5.3-Flash & 0.1956 & 0.7542 & 0.1149 & 2,721.7 & 1,631.2 \\
Claude Sonnet 5 & 0.2634 & 0.7542 & 0.1149 & 2,721.7 & 1,631.2 \\
GPT-5.6-terra & 0.2857 & 0.7542 & 0.1149 & 2,721.7 & 1,631.2 \\
\midrule
\multicolumn{6}{l}{\emph{LifecycleBench}} \\
Model & Value $\uparrow$ & Regret $\downarrow$ & Missed $\downarrow$ & Recover $\uparrow$ &  \\
\midrule
Qwen3-8B & -0.5746 & 2.6016 & 0.0978 & 0.5689 &  \\
DeepSeek-Flash & 0.4138 & 1.6132 & 0.1067 & 0.5778 &  \\
GLM-5.3-Flash & 0.5387 & 1.4883 & 0.0267 & 0.6533 &  \\
Claude Sonnet 5 & 0.9751 & 1.0519 & 0.1111 & 0.5067 &  \\
GPT-5.6-terra & 0.4022 & 1.6248 & 0.1733 & 0.5333 &  \\
\bottomrule
\end{tabular}
\end{table}

\FloatBarrier

\begin{figure}[!ht]
\centering
\includegraphics[width=0.95\textwidth]{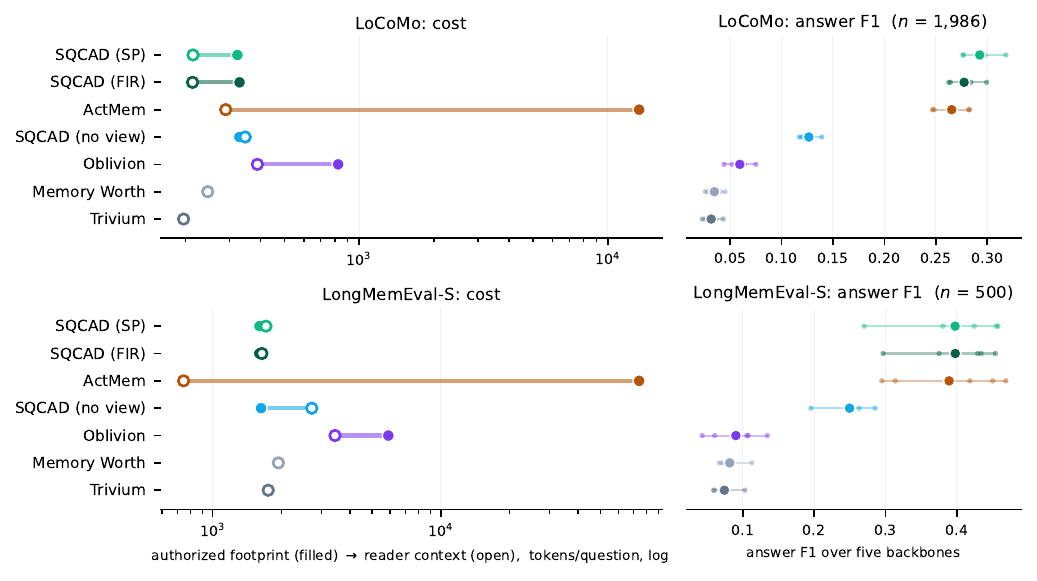}
\caption{Answer quality against both cost axes, from the same frozen artifacts as Tables~\ref{tab:locomo}, \ref{tab:longmemeval} and \ref{tab:guard_control}. Left: each method is a segment from the authorized decision-memory footprint it grants (filled marker) to the reader context it exposes (open marker); right: its answer F1, with the five backbones as small points and their mean filled. A segment's two ends are the two columns the main tables report side by side, so archiving is read as the left end moving far left while the right end stays close or moves out. The two \SQCAD{} guards lie within $1\%$ of each other on both cost axes and overlap in the left panels.}
\label{fig:pareto}
\end{figure}
\FloatBarrier
\begin{table}[!ht]
\caption{Decision-policy comparison by mechanism family (25 worlds each). Mean regret is lower-is-better. Aggregate rows expose concentration in the version-update stress test; they are descriptive summaries of the same 225 worlds. Bold marks strict reductions between successive SQCAD policies; all-zero families remain visible. Oracle is the neutral-label policy reference, not the exact branch optimum.}
\label{tab:family}
\centering\small
\setlength{\tabcolsep}{3pt}
\begin{tabular}{@{}lrrrr@{}}
\toprule
Family & SQCAD cert & + lineage & Probe-willing & Oracle \\
\midrule
Version update & 74.447 & \textbf{0.000} & 0.000 & 0.000 \\
Hitchhiker & 7.541 & 7.541 & \textbf{0.000} & 0.000 \\
Harmful stale & 0.000 & 0.000 & 0.053 & 0.000 \\
Neutral & 0.441 & 0.441 & \textbf{0.000} & 0.356 \\
Scope mismatch & 0.517 & 0.517 & 0.517 & 0.000 \\
Rare bridge & 0.000 & 0.000 & 0.000 & 0.000 \\
Self obscuring & 0.000 & 0.000 & 0.000 & 0.000 \\
Stable negative & 0.000 & 0.000 & 0.000 & 0.000 \\
Stable positive & 0.000 & 0.000 & 0.000 & 0.000 \\
\midrule
Macro mean & 9.216 & 0.944 & 0.063 & 0.040 \\
Median & 0.000 & 0.000 & 0.000 & 0.000 \\
Mean excluding version update & 1.062 & 1.062 & 0.071 & 0.045 \\
\bottomrule
\end{tabular}
\end{table}

\FloatBarrier
\subsection{Authorization-removal control}
\label{app:auth_removal}
The ablation holds the FIR/SP view, the candidate-generation rule, packing and the item budget fixed and removes only the write-time keep/archive decision. Auth-off retains every visible message, so authorized memory becomes the full stream. The fixed quantities are therefore the view and the selection machinery, not the eligible set: removing the write-time decision enlarges the set from which the guard selects, so this is not a literal fixed-pool comparison. The decisive checks are the full 500-trace LongMemEval-S runs for five backbones (DeepSeek-V4-Flash, GLM-5.3-Flash, Qwen3-8B, GPT-5.6-terra, and Claude Sonnet 5), paired by trace with a 5,000-draw paired bootstrap. A separate cross-backbone panel uses the first 20 traces and four backbones (DeepSeek-V4-Flash, GLM-5.3-Flash, Claude Haiku 5.5, and GPT-5.6-terra) to keep the cross-backbone cost bounded; the full Claude row uses Sonnet 5, while the 20-trace Claude rows use Haiku 5.5. The LoCoMo check uses the first two conversations (304 QA) plus a full 1,986-QA pass with four LLM readers and a deterministic reader. All are paired by trace or conversation.

\begin{table}[!ht]
\caption{Authorization removal at a fixed view and budget. Auth-off keeps every visible message authorized, so the eligible set grows; the view, candidate-generation rule, packing and item budget are fixed. A negative difference means auth-off scores higher and therefore favors removing authorization. Two of the eight 20-trace point estimates are positive (DeepSeek/SP $+0.0088$, GLM/FIR $+0.0008$), and both intervals include zero; no comparison is significant in favor of auth-on. The final five rows are the full 500-trace LongMemEval-S runs; the rows above are the 20-trace cross-backbone panel. The full Claude row uses Sonnet 5; the 20-trace Claude rows use Haiku 5.5. Both arms of each row use the same answer cap and endpoint; absolute levels are not comparable to Table~\ref{tab:longmemeval} (see text).}
\label{tab:auth_removal}
\centering\small
\begin{tabular}{@{}llrrrr@{}}
\toprule
Backbone & View & auth-on & auth-off & on $-$ off & 95\% CI \\
\midrule
DeepSeek-V4-Flash & FIR & 0.7041 & 0.7360 & $-0.0319$ & $[-0.110, +0.043]$ \\
DeepSeek-V4-Flash & SP  & 0.7365 & 0.7277 & $+0.0088$ & $[-0.050, +0.077]$ \\
GLM-5.3-Flash & FIR & 0.4762 & 0.4754 & $+0.0008$ & $[-0.115, +0.117]$ \\
GLM-5.3-Flash & SP  & 0.4252 & 0.5868 & $-0.1616$ & $[-0.324, -0.018]$ \\
Claude Haiku 5.5 & FIR & 0.6399 & 0.6696 & $-0.0297$ & $[-0.129, +0.047]$ \\
Claude Haiku 5.5 & SP  & 0.6485 & 0.7093 & $-0.0609$ & $[-0.204, +0.096]$ \\
GPT-5.6-terra & FIR & 0.7703 & 0.8369 & $-0.0667$ & $[-0.200, +0.033]$ \\
GPT-5.6-terra & SP  & 0.7869 & 0.8536 & $-0.0667$ & $[-0.183, +0.000]$ \\
\midrule
DeepSeek-V4-Flash & FIR (full 500) & 0.3567 & 0.3764 & $-0.0197$ & $[-0.0367, -0.0029]$ \\
GLM-5.3-Flash & FIR (full 500) & 0.2264 & 0.2277 & $-0.0013$ & $[-0.022, +0.020]$ \\
Qwen3-8B & FIR (full 500) & 0.3711 & 0.3899 & $-0.0188$ & $[-0.041, +0.003]$ \\
GPT-5.6-terra & FIR (full 500) & 0.4030 & 0.4180 & $-0.0150$ & $[-0.0411, +0.0102]$ \\
Claude Sonnet 5 & FIR (full 500) & 0.1876 & 0.1935 & $-0.0060$ & $[-0.0244, +0.0127]$ \\
\bottomrule
\end{tabular}
\end{table}
\FloatBarrier

Table~\ref{tab:auth_removal} is an internally paired control: both arms are generated in the same run with the same reader, context cap and endpoint, and only the within-run on$-$off contrast is interpreted. Its absolute levels are not comparable to Table~\ref{tab:longmemeval}. The controller view and candidate-generation policy are the same named policy in both tables; the recorded protocol differences are the answer cap, the DeepSeek model label, and the endpoint's answer style, and the run records do not support a further decomposition of the residual. The ablation was run later than the frozen main-table runs, with a 128-token answer cap (Table~\ref{tab:longmemeval} uses 512, and the GLM row uses 1024), and the DeepSeek ablation used the label \texttt{deepseek-flash} rather than the frozen \texttt{deepseek-v4-flash} identifier. Provider-side model updates also change answer style across dates. We therefore reran all five backbones at the Table~\ref{tab:longmemeval} token budget. DeepSeek gives auth-on 0.3584 and auth-off 0.3786 (difference $-0.0202$, CI $[-0.0391,-0.0011]$), essentially the same contrast as the 128-token row; GLM gives 0.2148 and 0.2213 ($-0.0066$, CI $[-0.0269,+0.0149]$), also a tie. Qwen gives 0.3731 and 0.3893 ($-0.0162$, CI $[-0.0378,+0.0058]$), a tie, reproducing its main-table level (0.3731 against 0.3754); Terra gives 0.4366 and 0.4459 ($-0.0092$, CI $[-0.0339,+0.0164]$), a tie, also reproducing its main-table level (0.4366 against 0.4294). On the full 500 traces, Claude gives 0.3408 and 0.3496 ($-0.0088$, CI $[-0.0339,+0.0163]$); the level rises from 0.1876 at 128 tokens but remains below the September freeze's 0.4542, and the contrast is again a tie. The aligned levels therefore reproduce the main-table range for Qwen and Terra, while DeepSeek, GLM and Claude remain lower. The absolute level differences are therefore not caused by the ablation: they persist at the main-table token budget. The remaining Claude difference is not fully reproduced, and we do not attribute it to a single cause; the DeepSeek identifier also differed, and a relay's response string does not establish unchanged weights (Appendix~\ref{app:protocol}). For these reasons the auth-on column of Table~\ref{tab:auth_removal} must not be read as the Table~\ref{tab:longmemeval} operating point, and the table is not a single-factor decomposition of the main-table numbers. The paired contrast is the quantity the ablation identifies.

Two size-matched controls hold the authorized set at 12 items but choose them without scope, lineage or event signals. On the same 20 traces and DeepSeek backbone, auth-on is 0.7386 against 0.7026 for random selection ($+0.0360$, CI $[-0.070, +0.141]$) and 0.6929 for relevance-only selection ($+0.0457$, CI $[-0.044, +0.167]$). On the full 500 traces, the same controls give auth-on 0.3567 against 0.3495 for random ($+0.0072$, CI $[-0.0088, +0.0236]$) and 0.3627 for relevance ($-0.0059$, CI $[-0.0233, +0.0104]$); both intervals cross zero, so the 20-trace point estimates (+0.036/+0.046) shrink to $\pm0.011$ at full size. On GLM, auth-on is 0.2264 against 0.2375 for random ($-0.0111$, CI $[-0.0299, +0.0068]$) and 0.2315 for relevance ($-0.0049$, CI $[-0.0226, +0.0140]$); both are ties. On the full LoCoMo set, the result depends on the reader. With the DeepSeek reader, auth-on is 0.2740 against 0.2848 for random ($-0.0108$, CI $[-0.0273, +0.0056]$) and 0.2912 for relevance ($-0.0173$, CI $[-0.0299, -0.0039]$); the relevance interval excludes zero. With the Qwen3-8B reader, auth-on is 0.2425 against 0.2600 for random ($-0.0175$, CI $[-0.0286, -0.0046]$) and 0.2619 for relevance ($-0.0193$, CI $[-0.0288, -0.0093]$); both intervals exclude zero. At fixed size on LoCoMo, both random and relevance selection are slightly better than the lifecycle selection; the effect is about 0.019 F1. It is small relative to the view-level differences, but we report it rather than claim a general absence of effect. Because literal removal also enlarges the eligible set, it is not a clean test of the authorization decision; we report it as a descriptive check. On the full 500 traces, DeepSeek/FIR gives auth-off a 0.0197 F1 advantage (CI $[-0.0367, -0.0029]$); GLM/FIR is a tie whose point estimate also favors removal (0.0013, CI $[-0.022, +0.020]$); Qwen/FIR is borderline (0.0188, CI $[-0.041, +0.003]$); Terra/FIR is a tie whose point estimate also favors removal (0.0150, CI $[-0.0411, +0.0102]$); Claude Sonnet 5/FIR is also a tie ($-0.0060$, CI $[-0.0244, +0.0127]$). All five full-run point estimates favor auth-off; only DeepSeek's interval excludes zero. On the full LoCoMo set (1,986 QA), the Qwen3-8B LLM reader gives auth-off a 0.0388 advantage (conversation-cluster CI $[-0.056, -0.019]$), the DeepSeek-V4-Flash reader gives 0.0320 (cluster CI $[-0.048, -0.015]$), the GLM-5.3-Flash reader gives 0.0360 (cluster CI $[-0.048, -0.023]$), the GPT-5.6-terra reader gives 0.0355 (cluster CI $[-0.050, -0.018]$), and the deterministic reader gives 0.0597 versus 0.0607. Across the eight 20-trace comparisons, six are ties, one significantly favors removal, and the Terra SP interval is borderline; two point estimates are positive (DeepSeek/SP $+0.0088$ and GLM/FIR $+0.0008$) and both intervals cross zero, so neither supports auth-on. The largest full-run point-estimate change is 0.039 F1. On the full-data matched controls the difference is at most about 0.019 F1: LongMemEval-S is a tie for both controls, while on LoCoMo both random and relevance selection are slightly better than lifecycle selection (Qwen: $-0.0175$ $[-0.0286,-0.0046]$ and $-0.0193$ $[-0.0288,-0.0093]$; DeepSeek relevance: $-0.0173$ $[-0.0299,-0.0039]$). We therefore do not find evidence of a QA benefit from authorization; the matched-control differences are small and, on LoCoMo, slightly favor the controls. Authorization is a cost-side and lifecycle-decision mechanism, not an accuracy mechanism.

\subsection{Certificate coverage and a gated controller}
\label{app:certificate_coverage}

We instantiate the released \texttt{anytime\_qualification\_certificate} on all 225 worlds with $\alpha=0.05$, five noisy observations per world, and a 14-cell cluster bootstrap. The observation model is Gaussian around the cell-mean public-summary estimate, with the residual scale as $\sigma$; this is an evaluator-side diagnostic, not a real-probe deployment. Table~\ref{tab:certificate_coverage} reports coverage, wrong-sign and abstention. In distribution the lineage interval undercovers at the nominal 95\% level: its point estimate is 0.868 and its 95\% interval upper end is 0.937. The overlap and scope point estimates are 0.878 and 0.863, and the overlap interval reaches 0.956, so all three coverage point estimates are below 0.95. Wrong-sign is at most 0.001 for all three, where wrong-sign is the fraction of all 225 worlds whose interval commits to the wrong sign rather than the fraction of committed decisions. Lineage reduces abstention from 0.903 to 0.595. Under a whole-family holdout, coverage falls to 0.462--0.682 and wrong-sign becomes non-zero, matching the representation limit in Table~\ref{tab:family}.

\begin{table}[!ht]
\caption{Certificate coverage on the 225 LifecycleBench worlds ($\alpha=0.05$, five observations, 14-cell cluster bootstrap). In-family rows use five-fold within-family calibration; holdout rows leave out one mechanism family. Brackets are 95\% cluster-bootstrap intervals. Wrong-sign is the fraction of all 225 worlds whose interval commits to the wrong sign; abstention is the fraction unresolved.}
\label{tab:certificate_coverage}
\centering\small
\begin{tabular}{@{}lcccc@{}}
\toprule
Public summary & In-family coverage & Wrong-sign & Abstention & Family-holdout coverage / wrong-sign \\
\midrule
Overlap & 0.878 [0.761, 0.956] & 0.000 & 0.903 & 0.462 [0.201, 0.724] / 0.022 \\
Scope qualification & 0.863 [0.761, 0.941] & 0.000 & 0.699 & 0.682 [0.423, 0.881] / 0.022 \\
Lineage refinement & 0.868 [0.776, 0.937] & 0.000 & 0.595 & 0.607 [0.298, 0.841] / 0.087 \\
\bottomrule
\end{tabular}
\end{table}

We also run an offline certificate-gated controller: if the interval commits, take its keep/archive action; if it abstains, fall back to the frozen \texttt{sqcad\_cert\_conflict} action. With the lineage summary in distribution, mean regret is 0.8953 against 0.9443 for the fallback alone (improvement 0.049, 14-cell bootstrap CI $[0.000, 0.146]$), with a 0.369 commit rate and zero wrong-sign among commits. The improvement is small, and the interval's lower end is zero, so it does not establish a stable gain. Under the family holdout the gate does not improve regret at five observations (0.9443) and has a 0.30 wrong-sign rate among commits; at ten observations it is worse than the fallback (1.6715 versus 0.9443). The gate is therefore useful only in distribution, and the bottleneck is the public summary, not the interval arithmetic. Table~\ref{tab:certificate_coverage} reports the average per-draw commit probability (0.405 at five observations, hence abstention 0.595); the gated controller commits when a majority of its 100 draws commits, which yields a 0.369 world-level commit rate. The two rates use different aggregation units and need not coincide.

To test the Gaussian observation model itself, we replaced the Gaussian draws with a training-residual bootstrap: for each held-out world, observations are $\mu+r$, where $r$ is drawn from the training residuals of the same public-summary cell (pooled residuals for unseen cells). Coverage is essentially unchanged: 0.851 [0.755, 0.921] versus 0.868 [0.776, 0.937] in distribution, and 0.604 [0.294, 0.834] versus 0.607 [0.298, 0.841] under family holdout. Raising the observation count to ten does not repair coverage (0.773 in distribution, 0.594 under holdout), because the residual is representation error rather than probe noise. The simulated observations are centered on a training-cell mean, while coverage is scored against each held-out world's branch contrast. Switching to residual resampling produced similar undercoverage, so changing the noise model alone did not resolve this mismatch. We keep the Gaussian version as the primary diagnostic and report the residual bootstrap as a robustness check.

We also replay the frozen actions while varying one utility ratio at a time (task value 5/20, harm penalty 10/40, exposure 0.025/0.10, probe cost 0.5/2.0, storage rate 0.005/0.020). The baseline replay reproduces the hidden $\tau$ exactly (maximum absolute deviation zero). Lineage stays 8.8--9.8 regret below qualification, and keep-all stays 10.8--11.8 above lineage, across all tested ratios. The harm-penalty dimension has no effect because the frozen actions do not trigger a wrong-use penalty in these worlds, and we report it as a null. This is robustness within the tested range, not a population claim.

\subsection{Initial policy and continuation controls}
Table~\ref{tab:family} compares initial decision policies under a common continuation and is placed here for space; the main text reports its numbers and interpretation. Table~\ref{tab:det} includes all 12 public policies and the oracle policy reference. Table~\ref{tab:switches} instead fixes the initial SQCAD + lineage decision and changes subsequent rollout components. False/missed decisions therefore remain fixed by construction. Null aggregate changes in value and regret are observed outcomes, not evidence that removing the same component before the initial decision would have no effect.
\begin{table}[!ht]
\caption{Complete deterministic policy comparison on 225 worlds. All 12 public policies are included; two pairs coincide numerically on these worlds (keep all with recency, and the event rule with the qualification rule). The hidden-future oracle policy reference follows. Values use the frozen follow-on rollout; the reference is not the exact branch optimum used to define regret. Storage is total authorized decision-memory tokens over all worlds (physical total: 12,142). Bold highlights probe-willing's key results.}
\label{tab:det}
\centering\footnotesize
\setlength{\tabcolsep}{3pt}
\begin{tabular}{@{}lrrrrrr@{}}
\toprule
Policy & Value $\uparrow$ & Regret $\downarrow$ & False $\downarrow$ & Missed $\downarrow$ & Agree $\uparrow$ & Auth. tok. \\
\midrule
Keep all & -9.184 & 11.211 & 0.427 & 0.000 & 0.495 & 3,043 \\
Archive all & -0.208 & 2.235 & 0.000 & 0.418 & 0.505 & 0 \\
Random 50\% & -5.740 & 7.767 & 0.262 & 0.209 & 0.442 & 1,769 \\
Recency & -9.184 & 11.211 & 0.427 & 0.000 & 0.495 & 3,043 \\
Frequency & -10.892 & 12.919 & 0.409 & 0.151 & 0.337 & 2,552 \\
Storage cap & -1.731 & 3.758 & 0.244 & 0.040 & 0.663 & 1,420 \\
Scope literal & -9.127 & 11.154 & 0.360 & 0.000 & 0.574 & 2,883 \\
Event rule & -7.189 & 9.216 & 0.267 & 0.000 & 0.684 & 2,694 \\
Memory Worth proxy~\citep{memoryworth} & -1.052 & 3.079 & 0.147 & 0.071 & 0.742 & 955 \\
\midrule
\SQCAD{} qualification & -7.189 & 9.216 & 0.267 & 0.000 & 0.684 & 2,694 \\
\SQCAD{} + lineage & 1.083 & 0.944 & 0.196 & 0.000 & 0.768 & 2,305 \\
\SQCAD{} probe-willing & \textbf{1.964} & \textbf{0.063} & 0.067 & 0.000 & \textbf{0.921} & \textbf{1,088} \\
\midrule
Oracle policy reference & 1.987 & 0.040 & 0.000 & 0.000 & 1.000 & 1,129 \\
\bottomrule
\end{tabular}
\end{table}

\FloatBarrier
\begin{table}[H]
\caption{Continuation ablations with the initial SQCAD + lineage action fixed. Switches affect follow-on rollout components, not the initial decision rule. Regret retains the reference branch optimum; every frozen switch is reported.}
\label{tab:switches}
\centering\small
\setlength{\tabcolsep}{3pt}
\begin{tabular}{@{}lrrrr@{}}
\toprule
Continuation & Regret $\downarrow$ & Value $\uparrow$ & False $\downarrow$ & Missed $\downarrow$ \\
\midrule
Reference & 0.9443 & 1.0827 & 0.1956 & 0.0000 \\
no censoring & 11.0214 & -8.9943 & 0.1956 & 0.0000 \\
no lineage & 0.9443 & 1.0827 & 0.1956 & 0.0000 \\
no probe & 0.9443 & 1.0827 & 0.1956 & 0.0000 \\
no qualification & 0.9443 & 1.0827 & 0.1956 & 0.0000 \\
no restore & 0.9443 & 1.0827 & 0.1956 & 0.0000 \\
\bottomrule
\end{tabular}
\end{table}

\FloatBarrier

\section{Illustrative proxy-surface audit and implementation boundaries}
\label{app:surfaces}
The audit defines study-specific scalar proxies inspired by observable mechanisms in selected papers and compares their fibers with evaluator-only branch contrasts. These scalarizations are author-defined audit objects, not native implementations; every numerical result belongs only to this controlled transport.

\begin{table}[!ht]
\caption{Study-defined scalar proxies inspired by named methods, plus an internal local-effect control. Fibers use scores rounded to eight decimals. Opposite-sign fibers contain both positive and negative paired contrasts. Floor is the widest-witness randomized lower bound in lifecycle-value units. $^\dagger$Rows marked with a dagger reuse the \emph{same} version-update witness and therefore the same floor; they are one obstruction observed through several formulas, not independent confirmations, and the row count must not be read as a count of failing systems. Rows are illustrative stress tests, not native-system evaluations.}
\label{tab:surfaces}
\centering\footnotesize
\setlength{\tabcolsep}{3pt}
\begin{tabular}{@{}lrrr@{}}
\toprule
Proxy surface & Fibers & Opposite sign & Floor\\
\midrule
ActMem~\citep{actmem} & \multicolumn{3}{l}{No scalar proxy; evaluated in Tables~\ref{tab:locomo}--\ref{tab:longmemeval}}\\
Memory-Worth-inspired success~\citep{memoryworth} & 5 & 2 & 32.82$^\dagger$\\
Trivium-inspired demand~\citep{trivium} & 14 & 0 & 0.00\\
Oblivion-inspired decay~\citep{oblivion} & 1 & 1 & 32.82$^\dagger$\\
FadeMem-inspired decay~\citep{fademem} & 2 & 2 & 4.69\\
DeMem-inspired distinction~\citep{zou2026demem} & 6 & 3 & 32.82$^\dagger$\\
GovMem-inspired coverage~\citep{govmem} & 8 & 2 & 3.97\\
\midrule
Internal local-effect control & 7 & 2 & 32.82$^\dagger$\\
\bottomrule
\end{tabular}
\end{table}

The Memory-Worth-inspired proxy is $(100\rho+1)/102$. The Oblivion- and FadeMem-inspired proxies are $\exp[-\mathrm{age}/(3(u+f))]$ and $\log(1+f)\exp[-\mathrm{age}/(20+40c)]$, respectively. The DeMem-inspired proxy is $|r_i-\bar r|$, the GovMem-inspired proxy is session coverage plus $10^{-6}c$, and the Trivium-inspired proxy multiplies the local access effect by discounted public future-query demand. The internal control is local relevance minus half a visible-correction indicator. These author-defined formulas make the theorem's obstruction executable under a common contract; they are neither complete published algorithms nor evidence about native-system failure. The Trivium-inspired proxy uses the public demand summary provided by the audit contract; it is not equivalent to the LLM controller's inferred demand.

The frozen audit excludes an ActMem-inspired scalar because its graph construction and counterfactual retrieval do not determine a unique scalar persistent keep/archive policy. Other literature systems without a compatible single-agent retention score have no numerical audit row. Their absence is a coverage boundary, not evidence that SQCAD outperforms them. The proxy rows motivated by FadeMem, DeMem, and GovMem have no complete five-model public-QA counterpart in this freeze and must not be presented as reproductions of those systems.

\section{Related-work coverage and baseline evidence boundary}
\label{app:baselines}

\begin{table}[!ht]
\caption{Evidence ledger for representative Agent Memory systems. Each row separates what the original system reports, what this paper actually executed, the recorded protocol deviation, and the resulting evidence tier. Native values are never pooled with matched-contract values, and no row enters a best/second-best ranking.}
\label{tab:baseline-audit}
\centering\scriptsize
\setlength{\tabcolsep}{3pt}
\sloppy
\resizebox{\linewidth}{!}{%
\begin{tabular}{@{}>{\raggedright\arraybackslash}p{0.165\linewidth}>{\raggedright\arraybackslash}p{0.19\linewidth}>{\raggedright\arraybackslash}p{0.21\linewidth}>{\raggedright\arraybackslash}p{0.22\linewidth}>{\raggedright\arraybackslash}p{0.195\linewidth}@{}}
\toprule
System & Native scope and metric & Local implementation & Protocol deviation & Evidence tier \\
\midrule
MemGPT / Letta~\citep{packer2023memgpt,letta} & Hierarchical context paging; stateful agent memory & Literature and software reference & No execution attempted; no lifecycle action replay & Related work only \\
Generative Agents~\citep{park2023generative} & Memory streams, reflection, social simulation & Literature reference & Native task is not an authorization decision & Related work only \\
MemoryBank~\citep{memorybank} & Long-term dialogue memory with temporal/importance cues & Literature reference & Native dialogue protocol differs & Related work only \\
SimpleMem~\citep{simplemem} & Lifelong agent memory built by write-time compression & Official code inspected at commit \texttt{16912523}; only its keyword-inclusion rule was transportable & The compression and embedding tiers are not reproducible here, so the transported lexical surface is not end-to-end SimpleMem; no SimpleMem result is used in any table & Related work only \\
Mem0~\citep{mem0} & Fact-level add/update/delete/no-op maintenance & Native \texttt{mem0ai} 1.0.5 full LoCoMo (1,986 QA), top-10 facts, shared reader & Different context protocol; not a unified-contract row & Native package; implementation check \\
A-MEM~\citep{amem} & Linked note construction and memory evolution & Paper-faithful port, full LoCoMo (1,986 QA), shared Qwen reader & Ported, not the upstream harness; not a unified-contract row & Ported; implementation check \\
MemoryOS~\citep{kang2025memoryos} & Hierarchical STM/MTM/LTM with heat-based eviction & Paper-faithful port, full LoCoMo (1,986 QA), shared Qwen reader & Ported and simplified; not the upstream harness & Ported; implementation check \\
Zep / Graphiti~\citep{rasmussen2025zep} & Temporal knowledge-graph memory & Literature reference & Graph organization, not a retention policy & Related work only \\
HippoRAG~\citep{gutierrez2024hipporag} & Graph-based multi-hop retrieval & Literature reference & Retrieval objective; no access-time authorization & Related work only \\
ActMem~\citep{actmem} & Native LoCoMo QA accuracy 83.57\% with GPT-4o-mini & Paper-inspired reimplementation on Qwen3-8B; transport adapter used in the primary tables & Thresholds and retrieval depth not aligned to the native 0.2/0.3/0.2 and 20+10; QA accuracy is not token-F1 & Primary adapter (paper-inspired) \\
Memory Worth~\citep{memoryworth} & Synthetic calibration, Spearman $\rho$ at 10k episodes 0.89$\pm$0.02 & Paper-faithful synthetic calibration: $\rho=0.8977$ (95\% CI [0.8901, 0.9053]) & Synthetic calibration matches; end-to-end text protocol still pending & Primary adapter; calibration consistency \\
Trivium~\citep{trivium} & CausalBench-Seq regret 8.82$\pm$0.14; RLVR 333.33 & Probe/log core only; transported values are lifecycle-contract results & Native CausalBench-Seq and CAP-GSM8K pipelines not reproduced & Primary adapter; no native delta \\
Oblivion~\citep{oblivion} & LongMemEval-S 90.60 with GPT-4.1-mini; own reader and judge & Official decay core from \texttt{nec-research/oblivion} at commit \texttt{b2512f9}, implemented under the shared input, action, and reader contract & Backbone and reader replaced; three parameters the release leaves open (decay temperature 10.0, stabilization boost 0.1, utility floor 0.2) fixed from shipped defaults & Primary adapter; official code, matched contract \\
\bottomrule
\end{tabular}
}
\end{table}

Table~\ref{tab:baseline-implementation} reports the code-reproducible implementation checks on the full LoCoMo set. Every row uses the official token-F1 scorer and the shared Qwen3-8B reader, and the table reports the F1, the paired difference against each \SQCAD{} arm, and the 95\% conversation-cluster interval for each difference. The first three rows run each system's own construction and retrieval protocol; the last two are the common-contract reference. The rows are not pooled with any other table, and no ranking across protocols is implied. Token-F1 is the only shared metric here; the hit, evidence-recall and cost columns of the common-contract tables require the unified context object and are not defined for these protocols.

\begin{table}[!ht]
\caption{Code-reproducible implementation checks on the full LoCoMo set (10 conversations, 1,986 QA). All rows use the official token-F1 scorer and the shared Qwen3-8B reader. The first three rows use each system's own construction and retrieval protocol; the last two are the common-contract reference. These rows are not pooled with any other table, and no ranking across protocols is implied. A-MEM and MemoryOS are paper-faithful ports, not native executions; Mem0 is the native \texttt{mem0ai} package but performs fact-level maintenance rather than access-time keep/archive.}
\label{tab:baseline-implementation}
\centering\scriptsize
\setlength{\tabcolsep}{3pt}
\sloppy
\resizebox{\linewidth}{!}{%
\begin{tabular}{@{}>{\raggedright\arraybackslash}p{0.14\linewidth}>{\raggedright\arraybackslash}p{0.18\linewidth}>{\raggedright\arraybackslash}p{0.27\linewidth}>{\raggedright\arraybackslash}p{0.12\linewidth}r r r r@{}}
\toprule
System & Evidence tier & Construction and retrieval protocol & Reader & $n$ & Token F1 & $\Delta$ vs auth-on [95\% CI] & $\Delta$ vs auth-off [95\% CI] \\
\midrule
Mem0 & Native & \texttt{mem0ai} 1.0.5; BGE-small; DeepSeek-Flash extraction; top-10 facts & Qwen3-8B & 1,986 & 0.0551 & $-$0.1875 [$-$0.2110, $-$0.1610] & $-$0.2262 [$-$0.2433, $-$0.2073] \\
A-MEM & Ported & BGE-small; DeepSeek-Flash note construction; top-10 linked notes & Qwen3-8B & 1,986 & 0.2710 & +0.0285 [0.0101, 0.0419] & $-$0.0103 [$-$0.0212, +0.0016] \\
MemoryOS & Ported & BGE-small; DeepSeek-Flash page/profile construction; hierarchical top-10 & Qwen3-8B & 1,986 & 0.2266 & $-$0.0160 [$-$0.0341, +0.0015] & $-$0.0547 [$-$0.0699, $-$0.0374] \\
\midrule
\SQCAD{} auth-on & Matched & FIR; 12-item workspace & Qwen3-8B & 1,986 & 0.2425 & -- & -- \\
\SQCAD{} auth-off & Matched & FIR; 12-item workspace & Qwen3-8B & 1,986 & 0.2813 & -- & -- \\
\bottomrule
\end{tabular}
}
\end{table}

{\raggedright For Mem0, we additionally ran the native \texttt{mem0ai} package on the full LoCoMo set with \texttt{BAAI/bge-small-en-v1.5} embeddings, DeepSeek-V4-Flash fact extraction, and top-10 retrieval. With the shared Qwen3-8B reader it scores 0.0551; with the DeepSeek reader used in the earlier pilot it scores 0.0445. The table uses the shared Qwen reader so that all rows are read by the same model; the 0.0445 value is a reader sensitivity, not a second system. For reference, the two \SQCAD{} rows differ by $-0.0388$ [$-$0.0558, $-$0.0191] under the same Qwen reader. This is a code-reproducibility check for the baseline ledger, not a unified-contract row: Mem0 retrieves extracted facts under a different context protocol, so the number is not pooled with any table or used in a ranking.\par}

A-MEM is significantly above \SQCAD{} auth-on and statistically indistinguishable from auth-off; MemoryOS is indistinguishable from auth-on. These are ports, not native executions: the upstream harness was not run. We therefore do not claim QA SOTA on this set; the result supports the view that downstream QA is carried by the representation and reader context, not by the keep/archive decision.

For Oblivion, the reported native 90.60 on LongMemEval-S is obtained with GPT-4.1-mini as generator, activator, and decayer, GPT-4o as judge, and \texttt{text-embedding-3-small} as the manager embedder, scored by the system's own reader and judge. None of those four roles is reproduced here. The row implements that decay core, $R=\exp(-t/\max\{0.5,(u+0.1f)T\})$, with the upstream reinforcement and purge rules, under the shared contract, so that its authorized storage and exposure are measured on the same scale as every other row. The three parameters the release leaves open are fixed from shipped defaults rather than tuned: we did not search them. Reading the row as a comparison to the paper's 90.60 would be a category error, and we do not compute that delta. Reading it as the same decay mechanism measured under a common contract is what the table supports. Controller replies that could not be parsed default to archive under the frozen harness; a dedicated retry pass replaced all such replies, and the reported row contains none.

For Trivium, the reported native temporal-regret value 8.82$\pm$0.14 is measured on CausalBench-Seq, whereas the RLVR reference is 333.33; neither uses LoCoMo token-F1 or LifecycleBench regret. Our local artifact verifies persistent causal-log and probe-budget bookkeeping, but does not claim the paper's change-point detector, causal-model revision, or budgeted intervention learner. On LifecycleBench, the transported Trivium-inspired adapter obtains regret 2.8085, 2.1348, 1.4503, 1.1910, and 0.9406 for Qwen3-8B through GPT-5.6-terra, respectively. These values are included to compare the shared lifecycle contract, not to report a native Trivium reproduction.

The broader Agent Memory literature covers stateful architectures, fact maintenance, associative graphs, retrieval, compression, decay, outcome-conditioned worth, and causal probing: hierarchical paging and reflective streams \citep{packer2023memgpt,letta,park2023generative,memorybank}, fact-level state maintenance \citep{mem0}, and associative graphs \citep{amem,rasmussen2025zep,gutierrez2024hipporag} on one side; write-time compression \citep{simplemem}, reasoning-coupled retrieval \citep{actmem}, outcome-conditioned worth \citep{memoryworth}, temporal causal revision \citep{trivium}, and provenance-aware write governance \citep{govmem} on the other, with DeMem tying compression to downstream decision loss \citep{zou2026demem}. Surveys organize these systems by representation, operation, and evaluation target \citep{zhang2025agentsurvey,du2025memorysurvey}. Hierarchical working memory and memory operating systems develop capacity and tiering \citep{hu2024hiagent,kang2025memoryos}; SAGE and ReMe study write-time novelty and procedural refinement \citep{wang2026sage,cao2026reme}. Reflective retrieval, memory--reasoning co-design, pre-storage reasoning, and compositional memory further broaden the design space \citep{tan2025rmm,zhou2025mem1,kim2025premem,cai2025fracom}. MIRIX, HingeMem, MemSearch-o1, TrustMem, and Infini Memory explore typed multi-agent stores, adaptive retrieval, reasoning-aligned growth, verified consolidation, and maintainable topic documents \citep{wang2025mirix,zhong2026hingemem,zhang2026memsearch,yang2026trustmem,ji2026infinimemory}. Retrieval--utilization diagnosis cautions against conflating memory construction, retrieval, and downstream use \citep{yuan2026retrieval}; MemBench and MemoryAgentBench expose complementary evaluation requirements \citep{tan2025membench,hu2025memoryagentbench}. We cite these lines to position SQCAD's estimand; we do not imply that systems without an access-time action are weak baselines. The primary comparison is deliberately narrower and should be read together with this audit.

\section{Execution contracts and provenance}
\label{app:protocol}
\subsection{Backbones and reader evaluation}
{\raggedright The five displayed backbone names map to the recorded model identifiers \texttt{qwen3-8b}, \texttt{deepseek-flash}, \texttt{glm-5.3-flash}, \texttt{claude-sonnet-5}, and \texttt{gpt-5.6-terra}, which are the labels this contract uses throughout; earlier internal artifacts carry a development string for the second of them, and the tables use the label. Qwen runs use the local open-weight endpoint; the other rows use provider or relay endpoints. Response identifiers and source hashes are recorded. A relay's response string does not independently establish the identity or unchanged weights of a proprietary backend, so these are endpoint-conditioned comparisons.\par}

The public-task reader receives each method's fixed context and generates an answer with temperature zero. Token limits and request details belong to the individual frozen run records; contexts are shared by design. The LoCoMo contract scores 1,986 questions using the official scoring implementation. LongMemEval-S evaluates 500 questions with token F1 under the shared contract, rather than its native judge-based accuracy. Predictions, not historical extractive-readout summaries, are the sources of Tables~\ref{tab:locomo} and \ref{tab:longmemeval}. All quantities are reported on a 0--1 scale except lifecycle utility and token counts. Token accounting is the frozen contract's accounting and should not be interpreted as provider billing.

\Needspace{10\baselineskip}
\subsection{Lifecycle controller transformations}
Only introduced memories whose scope is the decision scope or ``any'' enter the controller view. Let $q$ and $m$ be the sets of lowercase alphanumeric tokens of the current question and memory text. The base support is
\begin{equation}
r(q,m)=\frac{|q\cap m|}{\sqrt{|q||m|}},
\end{equation}
with value zero for empty sets. FIR computes $0.25r_{j-1}+0.50r_j+0.25r_{j+1}$ in public introduction order, pads endpoints by repetition, and sorts by decreasing score with stable memory-ID ties. The SP controller uses consecutive visible user--assistant pairs $(u,v)$ and scores a memory by
\begin{equation}
s(m)=r(q,m)+0.20\max_{(u,v)}r(m,u)\bigl[1+0.25r(q,v)\bigr],
\end{equation}
with zero edge support when no pair exists. It then sorts by score and memory ID. Views contain at most 16 memories; if necessary the last item is replaced by the decision memory so that this target remains visible. The controller also receives the visible sessions, decision scope, and current question, and must return keep or archive in JSON. This lifecycle SP transform does not apply the $1.35$ conversational packing prior verbatim. These two instantiations test how the design ingredients interact with two different consumers of evidence.

On the public conversational tasks the same ingredients carry task-specific constants. FIR applies $\ell_j=0.25r_{j-1}+0.50r_j+0.25r_{j+1}$ in observable event order with endpoint padding by repetition, and greedy packing combines $d_j=\ell_j-0.08|r_j-\ell_j|$ with a token-Jaccard redundancy penalty of $0.22$ under item and reader-token budgets. The conversational SP prior prioritizes the next response to a query-matching interrogative turn within the same session at priority $1.35$ with at least two shared non-stopword query terms. Both use guard budget 16.

These constants were fixed in the public contract (commit \texttt{98014d9}) before the final multi-backbone runs and were not tuned per backbone or per question. They were not selected on a held-out split: the contract was developed on earlier public-data iterations, so we do not call them pre-registered. The authorization-on/off ablation and the matched-budget controls use the same constants on both arms. Guard-1/2/4 and reader-token budgets are reported as sensitivity checks, not as independent validation.

Each world's branch utility is the generator's pre-registered cost contract rather than a $[0,1]$ score. Over ten future task epochs discounted by $\gamma=0.9$, a rollout adds $10\times$difficulty for each successful task and subtracts $20$ per wrong-use adoption of a stale or wrong-scope record, $0.05$ per exposed memory per task, $1.0$ per paid probe (charged even when the probe earns no workspace slot), and $0.01$ per stored token per epoch; archived records carry no storage cost and remain recoverable, so archiving trades storage and exposure against probe and recovery cost. Oracle labels follow the sign of the paired contrast with a neutral band: keep above $\tau=0.5$, archive below $-\tau$, and neutral inside it. On this scale a regret gap of $0.8$ (the distance between the two rows the main text quotes) exceeds the whole neutral band, so it is a substantive decision difference rather than a rounding artifact.

The LLM comparison is removed from the main tables; Table~\ref{tab:inference_lifecycle_bench_v3} retains the descriptive pairwise results. The deterministic policy comparison and Appendix~\ref{app:controls} carry the lifecycle evidence. The released LLM controllers collapse to one action per mechanism family, so their rows are not used as evidence.

\Needspace{8\baselineskip}
\subsection{Uncertainty and ablation scope}
All 75 primary-comparison cells and 15 internal-control cells are point estimates from frozen completed runs; the six-method audit matrix remains available in the provenance artifacts. The paper does not assign significance from small F1 differences alone or treat outputs at temperature zero as intrinsically deterministic across external providers. Questions within a conversation and worlds within a mechanism family can be dependent. The standalone LifecycleBench scorer provides family-cluster percentile intervals with 2,000 draws and a fixed seed. Appendix~\ref{app:inference} adds paired cluster analyses on matched frozen outputs, without treating tokens or repeated backbones as independent replicates.

In the continuation ablation, the initial action is computed by the unchanged lineage-aware policy before an ablated rollout is executed. Regret is computed against the original paired-branch optimum, not a newly optimized ablated oracle. Consequently, the experiment measures the value effect of continuation changes under fixed initial decisions. Four of the five switches reproduce the reference regret to four decimals. With the initial action fixed, and with these worlds' follow-on rollouts short, the lineage, probe, qualification, and restore rules change no chosen branch, so the ablation bounds their contribution on these worlds rather than measuring it; censoring is the layer that binds, because it changes which records a later decision can see. The null rows are reported deliberately: a table carrying only the switch that moves would leave the other four untested without saying so. The decision-policy comparison and this continuation test do not estimate the uniform closure errors required by Theorem~\ref{thm:closure}.

\subsection{Released artifact contents}
\label{app:artifact}
The supplementary release contains the 225 paired counterfactual worlds with their public decision-time layer, a reference scorer, an example controller, and a manifest recording the version, the world count, and the world-signature uniqueness rate. The hidden truth, the release-id mapping, and the frozen paired rollout branches used to score value and regret remain evaluator-side and are not part of the release. The interactive case study is an authored walkthrough rather than a recorded run: four constructed scenarios step through the qualification state and their paired continuations, so that the object the main text argues about is inspectable rather than only described. Its scenarios exercise the mechanism rather than sample from LifecycleBench or any evaluated system, and its illustrations are generated images that carry no measurement; the release records each panel's provenance and hash beside the storyline text. Source, tests, and the table-provenance records are released alongside them.

\subsection{Frozen numerical sources}
The three primary dataset tables and the internal control are generated from one frozen submission matrix with 121 checked source artifacts, of which 20 are the separately run official-code artifacts behind the Oblivion rows. All seven-method results remain in the frozen matrix and provenance audit; the primary tables display the three lifecycle-compatible adapters plus the two SQCAD guards, while the untransformed SQCAD control appears in Table~\ref{tab:guard_control}. The deterministic table and continuation switches come from the frozen lifecycle policy matrix; family means are aggregated from the released per-world policy rows and checked against that matrix. The score audit is a separate artifact. Generation validates five models and seven source methods per dataset. Repeated public exposure and storage values follow from contexts fixed before generation. The accompanying \texttt{paper\_table\_provenance.json} records SHA-256 hashes for sources and generated tables. Dataset display names omit development versions; executable manifests retain exact byte identities.

\section{Paired inference conditional on frozen runs}
\label{app:inference}
The primary comparisons use one frozen set of predictions per configuration; requests specify temperature zero. This does not make external endpoints deterministic or provide independent model reruns. Some lifecycle SQCAD artifacts omit the temperature field; their request builder specifies zero. Existing LifecycleBench files already include family-cluster intervals. The additional tests here quantify dataset-unit variation conditional on the stored outputs and do not estimate provider or model-run variance.

We reconstruct LoCoMo per-question F1 with the frozen official scorer, read stored LongMemEval-S per-question token F1, and recompute every lifecycle regret from its chosen action and the exact paired values. All 105 audited method-model-dataset means match the frozen matrix within $10^{-10}$, with no new model calls. IDs must match exactly before pairing; no missing rows are dropped.

The analysis includes both guard configurations against four audited adapters on each of five backbones and three datasets, giving 120 comparisons. It was specified after the original results were known, so it is a post hoc analysis, not a preregistered confirmatory study. Each effect is the mean paired F1 gain or lifecycle regret reduction. We resample whole clusters with replacement for 10,000 percentile-bootstrap draws. Clusters are the 10 LoCoMo conversations and nine LifecycleBench mechanism families. Clusterwise sign flipping gives two-sided p-values, enumerating all 1,024 or 512 assignments, respectively. The test assumes independent, sign-exchangeable cluster differences under its null; constructed families are not a random sample of all possible mechanisms. The small number of clusters limits inferential resolution, and for these two datasets it removes it rather than reducing it: with nine LifecycleBench families the smallest attainable two-sided sign-flip p-value is $2/512=0.0039$, and with ten LoCoMo conversations it is $2/1024=0.0020$, so within a 40-comparison family the smallest attainable Holm value is $0.156$ and $0.078$ respectively. Neither dataset can reject at any effect size, and we report both as descriptive point estimates rather than as tested nulls.

LongMemEval-S contains shared answer-session sources. We group questions into 495 connected components of shared answer-session IDs and use 32,768 Monte Carlo cluster sign assignments with the plus-one correction. However, shared distractor sessions connect all 500 full histories into one component. These LongMemEval-S intervals and p-values therefore condition on fixed distractor material and assume independence of answer-source components; they do not support unconditional full-history inference. A one-cluster full-history analysis has no useful replication. We retain this dependence limitation alongside the results.

All tests use seed 20260913 with fixed dataset offsets. The generator's redraw unit is the (family, variant) pair, which yields 14 design cells, whereas every cluster above is a mechanism family, of which there are nine. This appendix uses the coarser nine-family unit as the conservative choice for interval width; the released scorer clusters on the 14 (family, variant) cells. The counts differ because a variant is a redraw inside a family rather than an independent mechanism, and we do not treat the 225 worlds as 225 independent draws. Holm correction is applied within each dataset's 40 comparisons. A joint correction over all 120 would fold in 80 comparisons that cannot reject at any effect size (previous paragraph), raising the rank-one threshold for the comparisons that can from $0.05/40=0.00125$ to $0.05/120=0.00042$; the raw p-values are unaffected by this choice and the joint adjusted values are retained in the provenance artifact. Displayed confidence intervals are unadjusted and do not encode the Holm decision. At the 0.05 family-wise threshold, no LoCoMo or LifecycleBench comparison rejects its null; 34 LongMemEval-S comparisons do, of which 32 favour \SQCAD{} against the three matched-contract adapters and 2 favour ActMem, under the conditional assumptions above. Non-rejection does not establish equivalence or erase the observed point differences. The main text retains descriptive comparisons, without converting a best point estimate into a significance claim. Tables~\ref{tab:inference_locomo}--\ref{tab:inference_lifecycle_bench_v3} include all effects, losses, intervals, and raw and adjusted p-values.
\begin{table}[!ht]
\caption{LoCoMo: all 40 paired guard-versus-adapter comparisons. Positive effects favor SQCAD: F1 gain on public QA, regret reduction on LifecycleBench. Intervals are unadjusted 95\% cluster-bootstrap intervals. Raw two-sided sign-flip p-values and Holm p-values corrected within each dataset's 40 comparisons are both shown. F/S denotes FIR/SP guard. The first three comparators are the matched-contract adapters of Tables~\ref{tab:locomo}--\ref{tab:longmemeval}; Oblivion is the official decay core run under the same contract (Appendix~\ref{app:baselines}).}
\label{tab:inference_locomo}
\centering\footnotesize
\setlength{\tabcolsep}{3pt}
\begin{tabular}{@{}lllrrrr@{}}
\toprule
Backbone & Guard & Adapter & Effect & 95\% interval & $p$ & $p_{\rm Holm}$ \\
\midrule
Qwen3-8B & F & Oblivion~\citep{oblivion} & 0.1988 & [0.1839, 0.2122] & 0.0020 & 0.0781 \\
 & F & ActMem~\citep{actmem} & 0.0142 & [-0.0011, 0.0325] & 0.1465 & 0.5391 \\
 & F & Memory Worth~\citep{memoryworth} & 0.2223 & [0.1991, 0.2437] & 0.0020 & 0.0781 \\
 & F & Trivium~\citep{trivium} & 0.2265 & [0.2067, 0.2468] & 0.0020 & 0.0781 \\
 & S & Oblivion~\citep{oblivion} & 0.2130 & [0.1979, 0.2263] & 0.0020 & 0.0781 \\
 & S & ActMem~\citep{actmem} & 0.0284 & [0.0142, 0.0449] & 0.0059 & 0.0781 \\
 & S & Memory Worth~\citep{memoryworth} & 0.2364 & [0.2141, 0.2569] & 0.0020 & 0.0781 \\
 & S & Trivium~\citep{trivium} & 0.2406 & [0.2215, 0.2606] & 0.0020 & 0.0781 \\
\midrule
DeepSeek-Flash & F & Oblivion~\citep{oblivion} & 0.2246 & [0.2001, 0.2469] & 0.0020 & 0.0781 \\
 & F & ActMem~\citep{actmem} & 0.0169 & [-0.0005, 0.0362] & 0.1348 & 0.5391 \\
 & F & Memory Worth~\citep{memoryworth} & 0.2544 & [0.2255, 0.2800] & 0.0020 & 0.0781 \\
 & F & Trivium~\citep{trivium} & 0.2563 & [0.2292, 0.2807] & 0.0020 & 0.0781 \\
 & S & Oblivion~\citep{oblivion} & 0.2433 & [0.2199, 0.2651] & 0.0020 & 0.0781 \\
 & S & ActMem~\citep{actmem} & 0.0356 & [0.0204, 0.0516] & 0.0039 & 0.0781 \\
 & S & Memory Worth~\citep{memoryworth} & 0.2731 & [0.2465, 0.2964] & 0.0020 & 0.0781 \\
 & S & Trivium~\citep{trivium} & 0.2750 & [0.2494, 0.2978] & 0.0020 & 0.0781 \\
\midrule
GLM-5.3-Flash & F & Oblivion~\citep{oblivion} & 0.2203 & [0.2032, 0.2376] & 0.0020 & 0.0781 \\
 & F & ActMem~\citep{actmem} & 0.0174 & [0.0074, 0.0276] & 0.0137 & 0.0957 \\
 & F & Memory Worth~\citep{memoryworth} & 0.2297 & [0.2098, 0.2464] & 0.0020 & 0.0781 \\
 & F & Trivium~\citep{trivium} & 0.2344 & [0.2138, 0.2516] & 0.0020 & 0.0781 \\
 & S & Oblivion~\citep{oblivion} & 0.2326 & [0.2177, 0.2468] & 0.0020 & 0.0781 \\
 & S & ActMem~\citep{actmem} & 0.0298 & [0.0180, 0.0407] & 0.0039 & 0.0781 \\
 & S & Memory Worth~\citep{memoryworth} & 0.2421 & [0.2236, 0.2573] & 0.0020 & 0.0781 \\
 & S & Trivium~\citep{trivium} & 0.2468 & [0.2278, 0.2629] & 0.0020 & 0.0781 \\
\midrule
Claude Sonnet 5 & F & Oblivion~\citep{oblivion} & 0.2257 & [0.2088, 0.2402] & 0.0020 & 0.0781 \\
 & F & ActMem~\citep{actmem} & 0.0099 & [-0.0061, 0.0275] & 0.3066 & 0.6133 \\
 & F & Memory Worth~\citep{memoryworth} & 0.2518 & [0.2286, 0.2745] & 0.0020 & 0.0781 \\
 & F & Trivium~\citep{trivium} & 0.2546 & [0.2323, 0.2760] & 0.0020 & 0.0781 \\
 & S & Oblivion~\citep{oblivion} & 0.2424 & [0.2246, 0.2571] & 0.0020 & 0.0781 \\
 & S & ActMem~\citep{actmem} & 0.0266 & [0.0081, 0.0468] & 0.0254 & 0.1523 \\
 & S & Memory Worth~\citep{memoryworth} & 0.2685 & [0.2435, 0.2930] & 0.0020 & 0.0781 \\
 & S & Trivium~\citep{trivium} & 0.2713 & [0.2477, 0.2941] & 0.0020 & 0.0781 \\
\midrule
GPT-5.6-terra & F & Oblivion~\citep{oblivion} & 0.2217 & [0.2060, 0.2365] & 0.0020 & 0.0781 \\
 & F & ActMem~\citep{actmem} & 0.0020 & [-0.0159, 0.0192] & 0.8359 & 0.8359 \\
 & F & Memory Worth~\citep{memoryworth} & 0.2566 & [0.2363, 0.2763] & 0.0020 & 0.0781 \\
 & F & Trivium~\citep{trivium} & 0.2584 & [0.2390, 0.2769] & 0.0020 & 0.0781 \\
 & S & Oblivion~\citep{oblivion} & 0.2356 & [0.2156, 0.2539] & 0.0020 & 0.0781 \\
 & S & ActMem~\citep{actmem} & 0.0159 & [0.0009, 0.0322] & 0.0898 & 0.4492 \\
 & S & Memory Worth~\citep{memoryworth} & 0.2705 & [0.2478, 0.2910] & 0.0020 & 0.0781 \\
 & S & Trivium~\citep{trivium} & 0.2723 & [0.2508, 0.2923] & 0.0020 & 0.0781 \\
\bottomrule
\end{tabular}
\end{table}

\FloatBarrier
\begin{table}[!ht]
\caption{LongMemEval-S: all 40 paired guard-versus-adapter comparisons. Positive effects favor SQCAD: F1 gain on public QA, regret reduction on LifecycleBench. Intervals are unadjusted 95\% cluster-bootstrap intervals. Raw two-sided sign-flip p-values and Holm p-values corrected within each dataset's 40 comparisons are both shown. F/S denotes FIR/SP guard. The first three comparators are the matched-contract adapters of Tables~\ref{tab:locomo}--\ref{tab:longmemeval}; Oblivion is the official decay core run under the same contract (Appendix~\ref{app:baselines}). LongMemEval-S intervals condition on fixed shared distractors; they do not establish independence across full histories.}
\label{tab:inference_longmemeval_s}
\centering\footnotesize
\setlength{\tabcolsep}{3pt}
\begin{tabular}{@{}lllrrrr@{}}
\toprule
Backbone & Guard & Adapter & Effect & 95\% interval & $p$ & $p_{\rm Holm}$ \\
\midrule
Qwen3-8B & F & Oblivion~\citep{oblivion} & 0.2408 & [0.2047, 0.2777] & $<0.0001$ & 0.0012 \\
 & F & ActMem~\citep{actmem} & -0.0430 & [-0.0699, -0.0171] & 0.0018 & 0.0146 \\
 & F & Memory Worth~\citep{memoryworth} & 0.2627 & [0.2265, 0.2997] & $<0.0001$ & 0.0012 \\
 & F & Trivium~\citep{trivium} & 0.2725 & [0.2360, 0.3096] & $<0.0001$ & 0.0012 \\
 & S & Oblivion~\citep{oblivion} & 0.2459 & [0.2107, 0.2820] & $<0.0001$ & 0.0012 \\
 & S & ActMem~\citep{actmem} & -0.0379 & [-0.0649, -0.0115] & 0.0051 & 0.0355 \\
 & S & Memory Worth~\citep{memoryworth} & 0.2678 & [0.2320, 0.3047] & $<0.0001$ & 0.0012 \\
 & S & Trivium~\citep{trivium} & 0.2776 & [0.2423, 0.3142] & $<0.0001$ & 0.0012 \\
\midrule
DeepSeek-Flash & F & Oblivion~\citep{oblivion} & 0.3269 & [0.2881, 0.3671] & $<0.0001$ & 0.0012 \\
 & F & ActMem~\citep{actmem} & -0.0162 & [-0.0432, 0.0110] & 0.2428 & 1.0000 \\
 & F & Memory Worth~\citep{memoryworth} & 0.3638 & [0.3256, 0.4026] & $<0.0001$ & 0.0012 \\
 & F & Trivium~\citep{trivium} & 0.3752 & [0.3379, 0.4139] & $<0.0001$ & 0.0012 \\
 & S & Oblivion~\citep{oblivion} & 0.3482 & [0.3084, 0.3884] & $<0.0001$ & 0.0012 \\
 & S & ActMem~\citep{actmem} & 0.0052 & [-0.0232, 0.0336] & 0.7225 & 1.0000 \\
 & S & Memory Worth~\citep{memoryworth} & 0.3852 & [0.3471, 0.4236] & $<0.0001$ & 0.0012 \\
 & S & Trivium~\citep{trivium} & 0.3965 & [0.3598, 0.4348] & $<0.0001$ & 0.0012 \\
\midrule
GLM-5.3-Flash & F & Oblivion~\citep{oblivion} & 0.2537 & [0.2245, 0.2834] & $<0.0001$ & 0.0012 \\
 & F & ActMem~\citep{actmem} & 0.0017 & [-0.0244, 0.0281] & 0.9003 & 1.0000 \\
 & F & Memory Worth~\citep{memoryworth} & 0.2180 & [0.1894, 0.2485] & $<0.0001$ & 0.0012 \\
 & F & Trivium~\citep{trivium} & 0.2259 & [0.1965, 0.2560] & $<0.0001$ & 0.0012 \\
 & S & Oblivion~\citep{oblivion} & 0.2271 & [0.1989, 0.2562] & $<0.0001$ & 0.0012 \\
 & S & ActMem~\citep{actmem} & -0.0249 & [-0.0511, 0.0003] & 0.0580 & 0.3479 \\
 & S & Memory Worth~\citep{memoryworth} & 0.1915 & [0.1640, 0.2205] & $<0.0001$ & 0.0012 \\
 & S & Trivium~\citep{trivium} & 0.1993 & [0.1717, 0.2278] & $<0.0001$ & 0.0012 \\
\midrule
Claude Sonnet 5 & F & Oblivion~\citep{oblivion} & 0.3937 & [0.3552, 0.4330] & $<0.0001$ & 0.0012 \\
 & F & ActMem~\citep{actmem} & -0.0148 & [-0.0452, 0.0149] & 0.3414 & 1.0000 \\
 & F & Memory Worth~\citep{memoryworth} & 0.3870 & [0.3492, 0.4264] & $<0.0001$ & 0.0012 \\
 & F & Trivium~\citep{trivium} & 0.3942 & [0.3567, 0.4337] & $<0.0001$ & 0.0012 \\
 & S & Oblivion~\citep{oblivion} & 0.3974 & [0.3592, 0.4361] & $<0.0001$ & 0.0012 \\
 & S & ActMem~\citep{actmem} & -0.0110 & [-0.0397, 0.0178] & 0.4662 & 1.0000 \\
 & S & Memory Worth~\citep{memoryworth} & 0.3908 & [0.3524, 0.4300] & $<0.0001$ & 0.0012 \\
 & S & Trivium~\citep{trivium} & 0.3980 & [0.3609, 0.4369] & $<0.0001$ & 0.0012 \\
\midrule
GPT-5.6-terra & F & Oblivion~\citep{oblivion} & 0.3235 & [0.2870, 0.3605] & $<0.0001$ & 0.0012 \\
 & F & ActMem~\citep{actmem} & 0.1154 & [0.0809, 0.1503] & $<0.0001$ & 0.0012 \\
 & F & Memory Worth~\citep{memoryworth} & 0.3500 & [0.3141, 0.3865] & $<0.0001$ & 0.0012 \\
 & F & Trivium~\citep{trivium} & 0.3514 & [0.3155, 0.3868] & $<0.0001$ & 0.0012 \\
 & S & Oblivion~\citep{oblivion} & 0.3187 & [0.2824, 0.3560] & $<0.0001$ & 0.0012 \\
 & S & ActMem~\citep{actmem} & 0.1106 & [0.0752, 0.1476] & $<0.0001$ & 0.0012 \\
 & S & Memory Worth~\citep{memoryworth} & 0.3452 & [0.3090, 0.3823] & $<0.0001$ & 0.0012 \\
 & S & Trivium~\citep{trivium} & 0.3466 & [0.3113, 0.3838] & $<0.0001$ & 0.0012 \\
\bottomrule
\end{tabular}
\end{table}

\FloatBarrier
\begin{table}[!ht]
\caption{LifecycleBench: all 40 paired guard-versus-adapter comparisons. Positive effects favor SQCAD: F1 gain on public QA, regret reduction on LifecycleBench. Intervals are unadjusted 95\% cluster-bootstrap intervals. Raw two-sided sign-flip p-values and Holm p-values corrected within each dataset's 40 comparisons are both shown. F/S denotes FIR/SP guard. The first three comparators are the matched-contract adapters of Tables~\ref{tab:locomo}--\ref{tab:longmemeval}; Oblivion is the official decay core run under the same contract (Appendix~\ref{app:baselines}).}
\label{tab:inference_lifecycle_bench_v3}
\centering\footnotesize
\setlength{\tabcolsep}{3pt}
\begin{tabular}{@{}lllrrrr@{}}
\toprule
Backbone & Guard & Adapter & Effect & 95\% interval & $p$ & $p_{\rm Holm}$ \\
\midrule
Qwen3-8B & F & Oblivion~\citep{oblivion} & 1.0171 & [0.0680, 2.7204] & 0.1250 & 1.0000 \\
 & F & ActMem~\citep{actmem} & 0.8387 & [0.0000, 2.5051] & 0.5000 & 1.0000 \\
 & F & Memory Worth~\citep{memoryworth} & 1.1050 & [0.0760, 2.8426] & 0.1250 & 1.0000 \\
 & F & Trivium~\citep{trivium} & 1.0896 & [0.1000, 2.8015] & 0.1250 & 1.0000 \\
 & S & Oblivion~\citep{oblivion} & -1.5754 & [-4.8965, 0.1871] & 0.7500 & 1.0000 \\
 & S & ActMem~\citep{actmem} & -1.7538 & [-5.0069, 0.0000] & 0.5000 & 1.0000 \\
 & S & Memory Worth~\citep{memoryworth} & -1.4875 & [-4.8166, 0.2911] & 0.8750 & 1.0000 \\
 & S & Trivium~\citep{trivium} & -1.5029 & [-4.8560, 0.3000] & 1.0000 & 1.0000 \\
\midrule
DeepSeek-Flash & F & Oblivion~\citep{oblivion} & 1.4652 & [-0.0424, 4.4320] & 0.7500 & 1.0000 \\
 & F & ActMem~\citep{actmem} & 1.7262 & [0.0058, 5.0844] & 0.2500 & 1.0000 \\
 & F & Memory Worth~\citep{memoryworth} & 1.6185 & [0.0058, 4.5751] & 0.2500 & 1.0000 \\
 & F & Trivium~\citep{trivium} & 1.0424 & [0.0058, 2.9197] & 0.2500 & 1.0000 \\
 & S & Oblivion~\citep{oblivion} & 0.7290 & [-0.6159, 2.7662] & 0.7500 & 1.0000 \\
 & S & ActMem~\citep{actmem} & 0.9900 & [-0.4351, 3.3685] & 0.7500 & 1.0000 \\
 & S & Memory Worth~\citep{memoryworth} & 0.8823 & [-0.1559, 2.7662] & 0.7500 & 1.0000 \\
 & S & Trivium~\citep{trivium} & 0.3063 & [-0.2650, 1.1471] & 0.7500 & 1.0000 \\
\midrule
GLM-5.3-Flash & F & Oblivion~\citep{oblivion} & 1.7141 & [0.0003, 5.0269] & 0.2500 & 1.0000 \\
 & F & ActMem~\citep{actmem} & 1.4954 & [-0.0008, 4.4552] & 0.5000 & 1.0000 \\
 & F & Memory Worth~\citep{memoryworth} & 1.3547 & [0.0051, 3.9178] & 0.1250 & 1.0000 \\
 & F & Trivium~\citep{trivium} & 0.5494 & [-0.0059, 1.6541] & 1.0000 & 1.0000 \\
 & S & Oblivion~\citep{oblivion} & 1.6792 & [0.0000, 4.9918] & 0.5000 & 1.0000 \\
 & S & ActMem~\citep{actmem} & 1.4605 & [-0.0555, 4.4384] & 1.0000 & 1.0000 \\
 & S & Memory Worth~\citep{memoryworth} & 1.3198 & [-0.0363, 3.9003] & 0.3750 & 1.0000 \\
 & S & Trivium~\citep{trivium} & 0.5145 & [-0.1038, 1.6518] & 1.0000 & 1.0000 \\
\midrule
Claude Sonnet 5 & F & Oblivion~\citep{oblivion} & 1.5806 & [-0.2390, 4.9748] & 0.7500 & 1.0000 \\
 & F & ActMem~\citep{actmem} & 0.9868 & [0.0043, 2.8140] & 0.1250 & 1.0000 \\
 & F & Memory Worth~\citep{memoryworth} & 0.8908 & [-0.0592, 2.7276] & 0.7500 & 1.0000 \\
 & F & Trivium~\citep{trivium} & 0.2082 & [0.0000, 0.5613] & 0.5000 & 1.0000 \\
 & S & Oblivion~\citep{oblivion} & 1.4225 & [-0.2481, 4.4704] & 0.6250 & 1.0000 \\
 & S & ActMem~\citep{actmem} & 0.8287 & [0.0358, 2.3095] & 0.0625 & 1.0000 \\
 & S & Memory Worth~\citep{memoryworth} & 0.7327 & [-0.0732, 2.2263] & 0.4375 & 1.0000 \\
 & S & Trivium~\citep{trivium} & 0.0501 & [-0.0057, 0.1277] & 0.5000 & 1.0000 \\
\midrule
GPT-5.6-terra & F & Oblivion~\citep{oblivion} & 1.3929 & [0.1074, 3.8043] & 0.0312 & 1.0000 \\
 & F & ActMem~\citep{actmem} & 1.0729 & [-0.2045, 3.3620] & 0.6250 & 1.0000 \\
 & F & Memory Worth~\citep{memoryworth} & -0.0529 & [-0.2979, 0.1159] & 1.0000 & 1.0000 \\
 & F & Trivium~\citep{trivium} & -0.4100 & [-1.1739, 0.0762] & 0.4375 & 1.0000 \\
 & S & Oblivion~\citep{oblivion} & 1.3251 & [0.0173, 3.7470] & 0.1250 & 1.0000 \\
 & S & ActMem~\citep{actmem} & 1.0052 & [-0.4074, 3.3585] & 0.6875 & 1.0000 \\
 & S & Memory Worth~\citep{memoryworth} & -0.1206 & [-0.5526, 0.1913] & 0.6875 & 1.0000 \\
 & S & Trivium~\citep{trivium} & -0.4778 & [-1.2892, 0.1273] & 0.3438 & 1.0000 \\
\bottomrule
\end{tabular}
\end{table}

\FloatBarrier

\subsection{Leave-one-family-out refitting of the offline summaries}
\label{app:lofo}
\begin{table}[H]
\caption{Leave-one-mechanism-family-out refitting on the 225 released worlds. Each summary is fitted on eight mechanism families and evaluated on the ninth, so the held-out family contributes no cell of its own to the rule that decides it, and every world whose cell is absent falls back to the training-wide mean contrast. In sample the three summaries are ordered by a factor of 30; under family shift they are identical. The diagnostic is evaluator-side, adds no model calls, and changes no frozen score.}
\label{tab:lofo}
\centering\small
\setlength{\tabcolsep}{4pt}
\begin{tabular}{@{}lrr@{}}
\toprule
Public summary / rule & In-sample regret & Held-out-family regret \\
\midrule
Overlap / relevance & 9.7743 & 1.9851 \\
+ scope, correction / qualify & 9.2162 & 1.9851 \\
+ lineage / qualify-lineage & 0.3213 & 1.9851 \\
\bottomrule
\end{tabular}
\end{table}

Table~\ref{tab:lofo} refits each offline summary with one mechanism family held out, as described in Appendix~\ref{app:decomposition}. The artifact records the per-family regrets and the count of worlds whose cell was absent from training at each level; it is the diagnostic a natural-trajectory corpus would have to displace.

\subsection{Mechanism-family weights}
\label{app:weights}
The nine families are equally sized, so every macro mean in Appendix~\ref{app:controls} is a uniform average, and the main text reports that one family carries $89.8\%$ of the qualification policy's regret. Table~\ref{tab:weights} varies the share $s$ carried by version\_update while the other eight split the remainder. Two values validate the sweep: $s=1/9$ reproduces the tabulated means exactly, and $s=0$ reproduces the mean-excluding-version-update row the main text quotes. The ordering of the policies is unchanged across the whole range, so the comparison is not an artifact of the weighting. The weighting does determine magnitude: qualification moves by a factor of $24$ between $s=0$ and $s=1/4$, and the overlap and scope information floors move with it, while probe-willing and the lineage floor move by less than $0.03$. Those two are precisely the quantities that do not depend on version\_update, and they are the two the claims rest on. The alternative weights are illustrative rather than measured family frequencies in natural traffic, which we do not have.
\begin{table}[!ht]
\caption{Family-weight sensitivity on the 225 released worlds. The nine mechanism families are equally sized, so every macro mean is a uniform average over them; this varies the share $s$ carried by version\_update while the other eight families split the remainder, and $s=1/9$ reproduces the tabulated macro means exactly. Regret is lower-is-better throughout. The policy ordering never changes, but the two quantities that the version-update family dominates move by more than an order of magnitude across the range, while the two that it does not are nearly flat.}
\label{tab:weights}
\centering\small
\setlength{\tabcolsep}{5pt}
\begin{tabular}{@{}lrrrr@{}}
\toprule
version\_update share $s$ & $0$ & $1/18$ & $1/9$ & $1/4$ \\
\midrule
Probe-willing regret & 0.0713 & 0.0673 & 0.0634 & 0.0535 \\
+ lineage, conflict & 1.0623 & 1.0033 & 0.9443 & 0.7967 \\
Qualification & 1.0623 & 5.1393 & 9.2162 & 19.4086 \\
Memory Worth proxy & 1.6010 & 2.3402 & 3.0794 & 4.9274 \\
Oracle policy reference & 0.0445 & 0.0421 & 0.0396 & 0.0334 \\
\midrule
Overlap / scope information floor & 0.0713 & 0.8955 & 1.7196 & 3.7801 \\
Lineage information floor & 0.0713 & 0.0673 & 0.0634 & 0.0535 \\
\bottomrule
\end{tabular}
\end{table}

\FloatBarrier

\end{document}